%% file: main.tex
\documentclass{article}
\usepackage[T1]{fontenc}
\usepackage{microtype,graphicx,booktabs,calc,xcolor,tikz,placeins}
\newcommand{\sdsize}{\fontsize{6}{7}\selectfont}
\newcommand{\sd}[2][0.000]{\,\makebox[\widthof{\sdsize$\pm$#1}][l]{\sdsize$\pm$#2}}
\newcommand{\nosd}[1][0.000]{\,\makebox[\widthof{\sdsize$\pm$#1}]{}}
\usepackage{hyperref}
\usepackage{xurl}

\usepackage[preprint]{icml2027}
\usepackage{amsmath,amssymb,mathtools}
\usepackage{amsthm}
\newtheorem{proposition}{Proposition}

\definecolor{tolblue}{HTML}{0077BB}
\definecolor{tolorange}{HTML}{EE7733}
\colorlet{histkey}{tolblue!51}
\definecolor{tolteal}{HTML}{009988}
\definecolor{tolred}{HTML}{CC3311}
\usepackage{pifont}
\usepackage{enumitem}
\newcommand{\yes}{\textcolor{tolteal}{\ding{51}}}
\newcommand{\partly}{\textcolor{tolteal}{(\ding{51})}}
\newcommand{\no}{\textcolor{tolred}{\ding{55}}}
\colorlet{reached}{tolorange!26}
\colorlet{branchkey}{tolorange!82}
\icmltitlerunning{Unlocking Prefix Sharing in Time Series Foundation Models}

\begin{document}
\twocolumn[
  \icmltitle{Unlocking Prefix Sharing in Time Series Foundation Models}
  \begin{icmlauthorlist}
    \icmlauthor{Yunqin Zhu}{gt}
    \icmlauthor{Feng Qiu}{anl}
    \icmlauthor{Yao Xie}{gt}
  \end{icmlauthorlist}
  \icmlaffiliation{gt}{Georgia Institute of Technology, Atlanta, GA, USA}
  \icmlaffiliation{anl}{Argonne National Laboratory, Lemont, IL, USA}
  \icmlcorrespondingauthor{Yao Xie}{yao.xie@isye.gatech.edu}
  \icmlkeywords{time series foundation models, scenario-based forecasting, prefix sharing, efficient attention}
  \vskip 0.3in
]
\printAffiliationsAndNotice{}

\ifdefined\ispreprint
  \raggedbottom
  \clubpenalties 2 10000 0
  \widowpenalty=10000
\fi
\begin{abstract}
Time series foundation models (TSFMs) use the same history to draw many sample paths or forecast under different scenarios of future covariates, yet most implementations recompute that history per forecast. Language models avoid this by reusing the key--value (KV) cache of a shared prompt, but such reuse is exact only if the representation of the history does not depend on what differs between forecasts. By tracing this dependency across 14 TSFMs, we find that causal attention is neither necessary nor sufficient for sharing the full history. Sampling generally permits sharing with fixed normalization, whereas future covariates break it wherever the history attends to them. For these models, we mask that attention and let each scenario recompute a short window of recent history, optionally fine-tuning under the mask with the original model as a teacher. Our attention kernel FlashBranch then reads the shared history and each forecast's own tokens in one fused pass. Speedups over independent execution reach $2.9\times$ for sampling with Chronos-T5 and $23\times$ for scenario-based forecasting with TimesFM 3.0. Without fine-tuning, Timestral matches full-attention accuracy within 0.7\% on 14 long-history tasks at $4.5$--$10.2\times$ the speed. During training, sharing adds scenarios per history at comparable cost, reducing Chronos-3's simulated counterfactual effect error by 13--15\% at equal histories per update. Our framework enables efficient prefix sharing across diverse TSFMs. Code is available at \href{https://github.com/VinciZhu/FlashBranch}{github.com/VinciZhu/FlashBranch}.
\end{abstract}

\section{Introduction}

Forecasting under uncertainty often requires assessing multiple possible futures given the same observed history. In power system operations, for instance, a grid operator may generate hundreds of electricity demand trajectories to estimate the probability that demand exceeds available capacity~\cite{hong2016ProbabilisticElectricLoad}. Alternatively, to assess the sensitivity of demand to weather conditions, the operator may compare forecasts under different temperature scenarios, each specifying a possible trajectory of future temperatures~\cite{xie2018TemperatureScenarioGeneration}. Similar needs arise in supply chains, where retailers assess demand under alternative promotion schedules~\cite{cohen2017ImpactLinearOptimization}, and in healthcare, where clinicians compare outcomes under different treatment plans~\cite{melnychuk2022CausalTransformerEstimating}.

\begin{figure}[t]
\centering
\begin{tikzpicture}[x=0.1cm,y=0.16cm,every node/.style={font=\scriptsize}]
  \colorlet{histline}{tolblue}
  \def\history{plot[smooth] coordinates {(0,6) (2,7) (4,5.6) (6,6.6) (8,5.1) (10,6.1) (12,5.2) (14,5.8)}}
  \begin{scope}
    \draw[histline,thick] \history;
    \draw[semithick,tolorange] (14,5.8) -- (16,6.6) -- (18,6.1) -- (20,7.2) -- (22,6.8) -- (24,7.9);
    \draw[semithick,tolorange!60] (14,5.8) -- (16,5.2) -- (18,5.9) -- (20,5.0) -- (22,5.6) -- (24,4.9);
    \draw[semithick,tolorange!78] (14,5.8) -- (16,6.1) -- (18,5.4) -- (20,6.3) -- (22,5.9) -- (24,6.4);
    \draw[semithick,tolorange!68] (14,5.8) -- (16,5.5) -- (18,4.6) -- (20,4.9) -- (22,4.1) -- (24,4.4);
    \draw[semithick,tolorange!85] (14,5.8) -- (16,6.8) -- (18,7.3) -- (20,6.9) -- (22,7.8) -- (24,7.4);
    \draw[gray,dashed] (14,0) -- (14,9.5);
    \node[font=\scriptsize\bfseries] at (12,-1.6) {(a) Sample paths};
  \end{scope}
  \begin{scope}[xshift=2.8cm]
    \draw[histline,thick] \history;
    \foreach \c/\a/\b/\d in {tolorange/6.9/7.7/8.4, tolorange!78/5.95/6.05/6.15, tolorange!60/4.8/4.1/3.5} {
      \draw[semithick,\c] plot[smooth] coordinates {(14,5.8) (15.7,{(5.8+\a)/2+0.15}) (17.33,\a)};
      \draw[semithick,\c] plot[smooth] coordinates {(17.33,\a) (19,{(\a+\b)/2+0.1}) (20.67,\b)};
      \draw[semithick,\c] plot[smooth] coordinates {(20.67,\b) (22.3,{(\b+\d)/2+0.05}) (24,\d)};
      \fill[tolorange] (17.33,\a) circle (0.8pt) (20.67,\b) circle (0.8pt);
    }
    \draw[gray,dashed] (14,0) -- (14,9.5);
    \draw[gray,densely dotted] (17.33,0) -- (17.33,9.5) (20.67,0) -- (20.67,9.5);
    \node[font=\scriptsize\bfseries] at (12,-1.6) {(b) Quantile levels};
  \end{scope}
  \begin{scope}[xshift=5.6cm]
    \draw[histline,thick] plot[smooth] coordinates {(0,7.2) (2,8.0) (4,6.9) (6,7.7) (8,6.6) (10,7.4) (12,6.8) (14,7.3)};
    \draw[histline,thick] plot[smooth] coordinates {(0,1.6) (3,2.2) (6,1.4) (9,2.0) (12,1.5) (14,1.8)};
    \draw[semithick,tolorange!60] (14,1.8) -- (16,1.8) -- (16,3.0) -- (24,3.0);
    \draw[semithick,tolorange!78] (14,1.8) -- (24,1.8);
    \draw[semithick,tolorange] (14,1.8) -- (18,1.8) -- (18,0.6) -- (24,0.6);
    \draw[semithick,tolorange!60] plot[smooth] coordinates {(14,7.3) (19,6.2) (24,5.6)};
    \draw[semithick,tolorange!78] plot[smooth] coordinates {(14,7.3) (19,7.4) (24,7.3)};
    \draw[semithick,tolorange] plot[smooth] coordinates {(14,7.3) (19,8.4) (24,9.0)};
    \draw[gray,dashed] (14,0) -- (14,9.5);
    \node[black!70,anchor=west] at (0,9.6) {target};
    \node[black!70,anchor=west] at (0,3.6) {covariate};
    \node[font=\scriptsize\bfseries] at (12,-1.6) {(c) Covariate scenarios};
  \end{scope}
\end{tikzpicture}
\caption{Three ways to branch from the same history (blue). (a) Sample paths differ in their random draws. (b) At each dotted line, predictions at different quantile levels are fed back separately to forecast the next block. (c) Each covariate scenario specifies a future path (bottom) used to forecast the target (top).}
\label{fig:branches}
\vspace{2mm}
\captionsetup{type=figure}
\begin{tikzpicture}[x=0.2cm,y=0.2cm,every node/.style={font=\scriptsize}]
  \tikzset{
    back copy/.style={shift={(0.9,0.68)},fill=gray!40},
    middle copy/.style={shift={(0.45,0.34)},fill=gray!64,draw=white,line width=0.5pt}
  }
  \foreach \p/\title/\action in {0/{(a) Full prefix}/{Reuse}, 1/{(b) No prefix}/{Fix normalization},
      2/{(c) Partial prefix}/{Partition}, 3/{(d) No prefix}/{Decouple}} {
    \begin{scope}[xshift=\p*1.92cm,yshift=2.5mm]
      \foreach \sheet in {back copy,middle copy}
        \fill[\sheet] (0,8) rectangle (7.3,11.8);
      \fill[white] (0,8) rectangle (7.3,11.8);
      \foreach \r in {0,...,3} {
        \ifcase\p
          \fill[histkey] (0,8+\r) rectangle (5,8.8+\r);
        \or
          \fill[reached] (0,8+\r) rectangle (5,8.8+\r);
        \or
          \fill[histkey] (0,8+\r) rectangle (3,8.8+\r); \fill[reached] (3,8+\r) rectangle (5,8.8+\r);
        \or
          \ifnum\r=0 \fill[histkey] (0,8) rectangle (5,8.8); \else \fill[reached] (0,8+\r) rectangle (5,8.8+\r); \fi
        \fi
        \fill[branchkey] (5.3,8+\r) rectangle (7.3,8.8+\r);
      }
      \foreach \c in {1,...,4} \draw[white,line width=0.3pt] (\c,8) -- (\c,11.8);
      \node[font=\scriptsize\bfseries] at (3.65,13.8) {\title};
      \node[anchor=north,align=center,inner sep=0pt] at (3.65,7.20) {\action};
    \end{scope}
  }
  \draw[->,gray] (-0.9,9.25) -- (-0.9,13.05);
  \node[rotate=90,black!70] at (-2.1,11.15) {layer};
  \draw[->,gray] (3.65,6.64) -- (7.65,4.7);
  \draw[->,gray] (13.25,6.64) -- (9.25,4.7);
  \draw[->,gray] (22.85,6.64) -- (26.85,4.7);
  \draw[->,gray] (32.45,6.64) -- (28.45,4.7);
  \foreach \x/\keep in {4.8/5, 24/3} {
    \begin{scope}[xshift=\x*0.2cm]
      \foreach \sheet in {back copy,middle copy}
        \fill[\sheet] (\keep,0) rectangle (7.3,3.8);
      \fill[white] (\keep,0) rectangle (7.3,3.8);
      \foreach \r in {0,...,3} {
        \fill[histkey] (0,\r) rectangle (\keep,\r+0.8);
        \fill[reached] (\keep,\r) rectangle (5,\r+0.8);
        \fill[branchkey] (5.3,\r) rectangle (7.3,\r+0.8);
      }
      \foreach \c in {1,...,4} \draw[white,line width=0.3pt] (\c,0) -- (\c,3.8);
      \node at (2.2,-1.1) {history};
      \node at (6.9,-1.1) {branch};
    \end{scope}
  }
  \fill[histkey] (0,-3.8) rectangle (1.4,-3); \node[anchor=west] at (1.6,-3.4) {independent of the branch};
  \fill[reached] (19,-3.8) rectangle (20.4,-3); \node[anchor=west] at (20.6,-3.4) {may depend on branch input};
  \fill[branchkey] (0,-6) rectangle (1.4,-5.2); \node[anchor=west] at (1.6,-5.6) {branch tokens};
  \foreach \sheet in {back copy,middle copy}
    \fill[\sheet] (19,-6) rectangle (20.4,-5.2);
  \fill[white] (19,-6) rectangle (20.4,-5.2); \draw[gray!50] (19,-6) rectangle (20.4,-5.2);
  \node[anchor=west] at (21.4,-5.6) {computed per branch};
\end{tikzpicture}
\caption{Shareable history in the original model (top) and how we share it (bottom). Blue states are computed once and stacked copies per branch. Fixing normalization turns (b) into (a). Decoupling turns (d) into (c) with a recent window.}
\label{fig:sharing}
\end{figure}

\begin{table*}[t]
\centering\small
\caption{Prefix sharing in 14 TSFMs. We count how many of the $P$ history tokens all layers of the original model can share. The official implementations (Appendix~\ref{app:official}) may batch branches, cache states across steps or share them across branches (\yes{} yes, \partly{} partly, \no{} no, -- single pass). We evaluate the nine settings marked $\dagger$ end to end.}
\label{tab:models}
\setlength{\tabcolsep}{4pt}
\begin{tabular*}{\textwidth}{@{\extracolsep{\fill}}lllcccc@{}}
\toprule
& & & & \multicolumn{3}{c}{Official implementation} \\
\cmidrule(lr){5-7}
Model & One branch per & Where the branch input enters & Shareable prefix & Batched & Cached & Shared \\
\midrule
\multicolumn{7}{@{}l}{\emph{(a) Full prefix.} The history is independent of the branch input.} \\
Chronos-T5$^\dagger$ & Sample path & Decoder only & $P$ & \yes & \yes & \partly \\
Toto 1.0$^\dagger$ & Sample path & After the history, under causal attention & $P$ & \yes & \yes & \no \\
Lag-Llama & Sample path & After the history, with KV caching enabled & $P$ & \yes & \partly & \no \\
PathFM$^\dagger$ & Sample path & Flow blocks with common covariates & $P$ & \yes & -- & \yes \\
TimesFM 2.5 & Covariate scenario & Linear regression outside the network & $P$ & \yes & \yes & \no \\
\midrule
\multicolumn{7}{@{}l}{\emph{(b) No shareable prefix.} The branch input affects the history through normalization alone.} \\
Moirai-MoE$^\dagger$ & Sample path & Normalization includes generated values & $0$ & \yes & \no & \no \\
Moirai 2.0$^\dagger$ & Quantile level & Normalization includes predicted quantiles & $0$ & \yes & \no & \no \\
\midrule
\multicolumn{7}{@{}l}{\emph{(c) Partial prefix.} The branch input affects only the most recent history tokens.} \\
TimesFM 3.0$^\dagger$ & Covariate scenario & Patches include the next 64 covariate values & $P{-}2$ & \yes & -- & \no \\
\midrule
\multicolumn{7}{@{}l}{\emph{(d) No shareable prefix.} Attention or recurrence propagates the branch input throughout the history.} \\
Moirai 1.1 & Covariate scenario & History attends to future covariate tokens & $0$ & \yes & -- & \no \\
Chronos-2$^\dagger$ & Covariate scenario & History attends to future covariate tokens & $0$ & \yes & -- & \no \\
Chronos-Bolt & Quantile level & Bidirectional attention to predicted quantiles & $0$ & \yes & \no & \no \\
Chronos-3 & Quantile level & Bidirectional attention to predicted quantiles & $0$ & \yes & \no & \no \\
Chronos-3$^\dagger$ & Covariate scenario & History attends to future covariate tokens & $0$ & \yes & -- & \no \\
TiRex-2 & Covariate scenario & Backward recurrence over the covariates & $0$ & \yes & -- & \no \\
Timestral$^\dagger$ & Covariate scenario & Attention and covariate normalization & $0$ & \yes & -- & \no \\
\bottomrule
\end{tabular*}
\end{table*}

Across these applications, forecasts share the same observed history but differ in their random draws or assumed trajectories of future covariates. A similar computational structure arises even within a single forecast. Some models, for example, extend their forecasts one block at a time and feed back the predictions at each quantile level separately to forecast the next block~\cite{liu2025Moirai20When}. We refer to the computation specific to each sample path, quantile level, or covariate scenario as a \emph{branch} (Figure~\ref{fig:branches}).

Although branches are typically processed in a single batch, most implementations still recompute or copy the history for each one (Table~\ref{tab:models}). This repetition is especially costly for time series foundation models (TSFMs), which often condition on long histories to produce comparatively short forecasts. Chronos-2~\cite{ansari2025Chronos2UnivariateUniversal} accepts up to 8192 observations and Chronos-3~\cite{amazon2026ChronosSmall} up to 32768, yet forecasts on fev-bench tasks with known covariates span only 8 to 168 steps~\cite{shchur2026FevBenchRealisticBenchmark}.

Could we instead encode the history once for all branches? Consider forecasting tomorrow’s electricity demand at 20°C and 35°C. Yesterday’s demand was 14 MWh in both cases. Yet if history tokens attend to tomorrow’s temperature, the model may represent yesterday’s demand differently. \emph{The past is the same, but its representation may depend on the future.} In language models, causal attention enables \emph{prefix sharing} by keeping prompt states independent of any continuation~\cite{kwon2023EfficientMemoryManagement,zheng2024SGLangEfficientExecution}. In forecasting, however, causal attention is neither necessary nor sufficient for sharing the full history. A causal model may already incorporate future temperatures into history tokens before attention, whereas a bidirectional encoder can share the history across samples under a fixed weather forecast~\cite{yao2026PathFMFastGenerative,zhu2026OutageDiTGenerativeFoundation}.

The key question is therefore whether branch-specific inputs can influence the history states. We trace these dependencies across 14 TSFMs (Figure~\ref{fig:sharing}, Section~\ref{sec:analysis}). In some models, fixing the normalization statistics is sufficient to restore sharing. In others, future covariates influence every history state through attention, so blocking this interaction with an attention mask enables sharing but can reduce forecast accuracy. To recover most of the lost accuracy, we encode the full history once and allow each scenario to update its own copy of only a short window of recent observations. When this window alone is insufficient, we further fine-tune the model under the resulting mask with the original model as a teacher (Sections~\ref{sec:adapting} and~\ref{sec:scenario-eval}).

Prefix sharing also applies to training when the same history is paired with multiple scenarios, as when learning intervention effects from a simulator that provides the outcome of each intervention. Summing the gradients across branches then allows the model to learn from all outcomes with a single backward pass through the history (Section~\ref{sec:training}). Training on more scenarios at comparable cost in turn yields more accurate effect estimates (Section~\ref{sec:training-eval}).

In both settings, sharing the history states removes redundant computation, but standard attention kernels still read the shared history separately for each branch. To remove this redundant memory traffic, we develop FlashBranch, an extension of FlashAttention-4 (FA-4)~\cite{zadouri2026FlashAttention4Algorithm}, which loads the prefix once for multiple short branches and processes them in a single fused pass (Section~\ref{sec:execution}). Together, our analysis and methods form a unified framework for identifying when prefix sharing is possible and enabling it across diverse TSFM architectures. Our contributions are tri-fold:
\begin{itemize}[leftmargin=*,topsep=4pt,itemsep=4pt,parsep=0pt]
\item \textbf{Conditions for exact sharing.} Our analysis of 14 TSFMs identifies which history states can be shared and shows that causal attention is neither necessary nor sufficient for sharing the full history across branches.
\item \textbf{Model adaptation and efficient execution.} A recent window enables sharing while preserving sensitivity to future covariates, and FlashBranch computes attention over shared and branch-specific tokens in a single fused pass without reloading the history for each branch.
\item \textbf{Benefits for forecasting and training.} Extensive experiments with nine TSFMs, covering all three branch types and extending to multi-scenario training, show that sharing substantially reduces computational cost while largely preserving forecast accuracy. For example, sharing accelerates scenario-based forecasting with TimesFM 3.0 by up to $23\times$ over independent execution and, during training, reduces Chronos-3's counterfactual effect error by 13--15\% at equal histories per update.
\end{itemize}

\section{Problem Formulation}
\label{sec:background}

Let $x_{1:T}$ denote the observed history up to the forecast origin $T$ and $H$ the forecast horizon. The $K$ branches share this history but differ in their \emph{branch input} $b_k$ (Figure~\ref{fig:branches}). We write each forecast as
\begin{equation}
\hat{y}^{(k)} = f_\theta\bigl(x_{1:T},\, b_k\bigr), \qquad k = 1,\dots,K.
\label{eq:branches}
\end{equation}
The output can be a full forecast or one decoding step. In \emph{sampling}, $b_k$ contains the random draws for one sample path. An autoregressive model draws values as it decodes, whereas a flow model such as PathFM starts from a draw of initial noise. In \emph{autoregressive multi-quantile decoding}, $b_k$ contains predictions for the previous block at one quantile level, such as 0.5 or 0.9. For example, Moirai 2.0 pools the $K$ sets of predictions to obtain the next block of quantile forecasts. In \emph{scenario-based forecasting}, $b_k=c^{(k)}_{T+1:T+H}$ specifies a path of future covariates, such as a treatment schedule~\cite{melnychuk2022CausalTransformerEstimating}.

A layer with $P$ history tokens and $L$ new tokens per branch processes $K(P+L)$ tokens under independent execution. If all branches could share the history states, the layer would process just $P+KL$ tokens. We next determine which states can be shared.

\section{Shareability Analysis}
\label{sec:analysis}

\paragraph{When can a history state be shared?}
Even with causal attention, a history state can depend on the branch, as in TimesFM 3.0, where the last history tokens take future covariates as input. For each model, we therefore ask whether a branch can affect the state $h_t^\ell$ of history token $t$ at layer $\ell$.

To do so, we unroll decoding into a directed acyclic graph whose edges connect inputs to operations that may use them, including preprocessing, attention, masking and routing. We trace backward from forecasts to discard unused states, then forward from branch inputs. Let $\mathcal S^\star$ contain the retained history states that no branch input can reach.

\begin{proposition}[Characterization of Exact Prefix Sharing]\label{prop:max}
Computing the states in $\mathcal S^\star$ once for all branches preserves every forecast for any deterministic node functions. No larger set of retained history states has this property.
\end{proposition}

Appendix~\ref{app:equivalence} gives the proof. A trained model may ignore some dependencies, which would permit further sharing. Section~\ref{sec:exactness} tests the predicted boundary.

\paragraph{Prefix length and computational savings.}
The same embedding can yield different states across branches in later layers (Figure~\ref{fig:sharing}d). To use one cache layout across layers, we choose the longest prefix whose retained states all belong to $\mathcal S^\star$. To quantify the savings, let $M$ count history tokens encoded once and $W\le P$ those computed per branch. Partitioning the history gives $M=P-W$. To let earlier tokens attend to recent observations, the mask in Section~\ref{sec:transform} encodes all $P$ tokens once ($M=P$) and recomputes the last $W$ per branch. The ratio of original to new token counts is
\[
  \frac{K(P+L)}{M+K(W+L)}
  \;\longrightarrow\; \frac{P+L}{W+L}
  \quad\text{as } K\to\infty.
\]
Each branch thus saves $P-W$ tokens. These savings pay for the shared pass of a recent window when $K(P-W)>P$.

\paragraph{Findings across 14 TSFMs.}
Five models permit full reuse (Table~\ref{tab:models}). In TimesFM 3.0~\cite{google2026TimesFMPyTorch}, each 32-step patch includes the next 64 covariate values, so only the last two see the future. Causal attention protects the first $P-2$ patches. In the other eight models the branch input reaches even the first token, through normalization alone in two cases and attention or recurrence in six. The source of this dependence guides how we adapt the model.

\section{Enabling Prefix Sharing}
\label{sec:transform}

\subsection{Exact Sharing without Model Changes}

When all retained history states are independent of the branch, we encode the full history once ($W=0$). Chronos-T5 permits this because only its decoder uses random draws. If the last $W$ tokens depend on the branch, we partition at $P-W$ (Figure~\ref{fig:sharing}a,c). Each TimesFM 3.0 scenario then recomputes two patches, which can read the shared prefix without changing any of its states.

\subsection{Adapting the Model to Enable Sharing}
\label{sec:adapting}

\paragraph{Fixing the normalization statistics.}
Moirai-MoE~\cite{liu2025MoiraiMoEEmpoweringTime} and Moirai 2.0~\cite{liu2025Moirai20When} update their location and scale after each decoding step, so the same observation can take different normalized values across branches. Computing both statistics once from the observed history enables reuse and changes accuracy only slightly on most tasks (Section~\ref{sec:scenario-eval}).

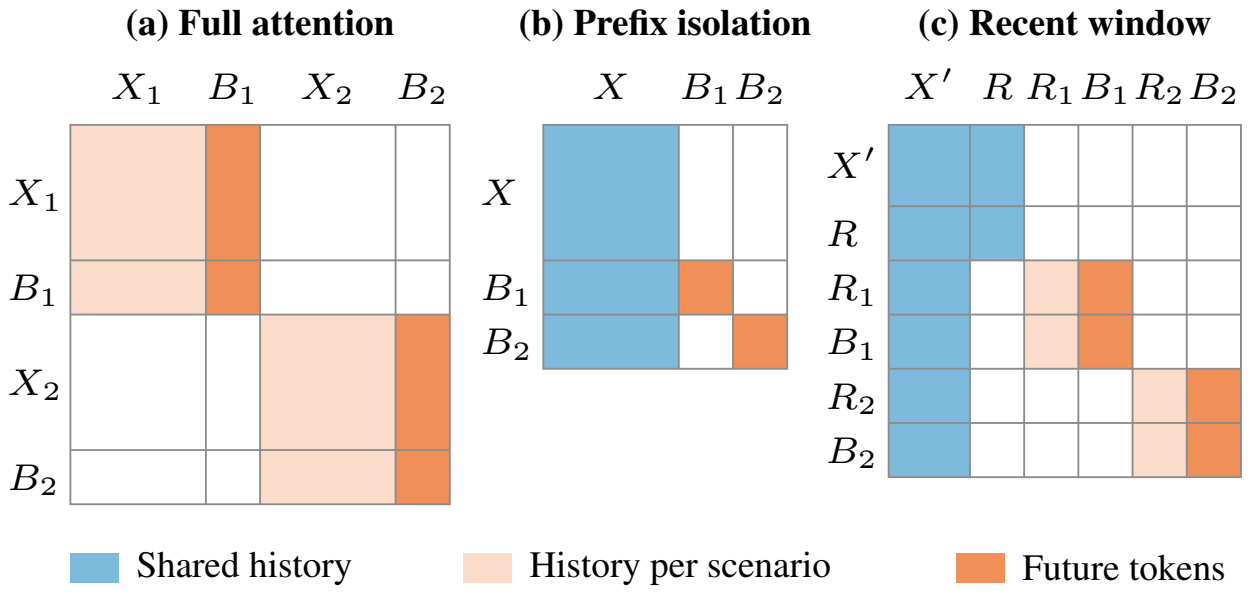
\begin{figure}[t]
\centering
\begin{tikzpicture}[x=10.2pt,y=-10.2pt,every node/.style={font=\scriptsize,inner sep=0pt},
    boundary/.style={draw=black!45,line width=0.35pt},
    axislabel/.style={text height=4.8pt,text depth=0pt},
    panel/.style={font=\scriptsize\bfseries}]
  \def\masklabels#1{%
    \foreach \pos/\sym in {#1}{
      \node[axislabel] at (\pos,-0.72) {$\sym$};
      \node[axislabel,anchor=west] at (-1.18,\pos) {$\sym$};
    }}
  \begin{scope}
    \node[panel] at (3.5,-1.83) {(a) Full attention};
    \foreach \i in {0,3.5}{
      \fill[reached] (\i,\i) rectangle ++(2.5,3.5);
      \fill[branchkey] (\i+2.5,\i) rectangle ++(1,3.5);
    }
    \draw[boundary] (0,0) rectangle (7,7);
    \foreach \i in {2.5,3.5,6}
      \draw[boundary] (0,\i) -- (7,\i) (\i,0) -- (\i,7);
    \masklabels{1.25/X_1,3/B_1,4.75/X_2,6.5/B_2}
  \end{scope}
  \begin{scope}[xshift=89pt]
    \node[panel] at (2.25,-1.83) {(b) Prefix isolation};
    \fill[histkey] (0,0) rectangle (2.5,4.5);
    \fill[branchkey] (2.5,2.5) rectangle (3.5,3.5) (3.5,3.5) rectangle (4.5,4.5);
    \draw[boundary] (0,0) rectangle (4.5,4.5);
    \foreach \i in {2.5,3.5}
      \draw[boundary] (0,\i) -- (4.5,\i) (\i,0) -- (\i,4.5);
    \masklabels{1.25/X,3/B_1,4/B_2}
  \end{scope}
  \begin{scope}[xshift=154pt]
    \node[panel] at (3.25,-1.83) {(c) Recent window};
    \fill[histkey] (0,0) rectangle (1.5,6.5) (1.5,0) rectangle (2.5,2.5);
    \foreach \i in {2.5,4.5}{
      \fill[reached] (\i,\i) rectangle ++(1,2);
      \fill[branchkey] (\i+1,\i) rectangle ++(1,2);
    }
    \draw[boundary] (0,0) rectangle (6.5,6.5);
    \foreach \i in {1.5,2.5,...,5.5}
      \draw[boundary] (0,\i) -- (6.5,\i) (\i,0) -- (\i,6.5);
    \masklabels{0.75/X',2/R,3/R_1,4/B_1,5/R_2,6/B_2}
  \end{scope}
  \foreach \off/\shade/\keyname in {0/histkey/Shared history,7.25/reached/History per scenario,16.35/branchkey/Future tokens}{
    \fill[\shade] (\off,7.9) rectangle ++(0.9,0.55);
    \node[anchor=west] at (\off+1.2,8.175) {\keyname};
  }
\end{tikzpicture}
\caption{Temporal attention for two scenarios ($P=5$, $L=2$). Rows are queries and shaded cells mark visible keys. (a) Each scenario has a copy $X_k$ of the history. (b) Both share $X$. (c) With $W=2$, $X'$ still attends to $R$, while branch $k$ reads $R_k$ instead.}
\label{fig:visibility}
\end{figure}

\paragraph{Decoupling.}
In Chronos-2, \emph{full attention} lets history and future tokens attend to one another. To \emph{decouple} history from future covariates, \emph{prefix isolation} ($W=0$) restricts history queries to history keys (Figure~\ref{fig:visibility}a,b). The history states are then identical across scenarios and can be computed once for all branches.

Recent observations help interpret earlier events, yet their representation can depend on the scenario. We therefore encode the full history $X=[X',R]$ once and give each scenario its own copy $R_k$ of the last $W$ tokens (the \emph{recent window}), restoring part of this interaction. Each copy retains the positions of $R$. Its tokens and the future tokens $B_k$ attend to one another and to the earlier history $X'$ (Figure~\ref{fig:visibility}c). For Chronos-2 and Chronos-3, varying $W$ from zero to $P$ takes the model from prefix isolation to full attention.

The same separation must hold for any operation that mixes history with branch inputs. In Chronos-3, each series has a phase pooled from its history states. The shared pass uses the full history, and each branch pools the earlier states with its own window. In Timestral~\cite{petralia2026Timestral}, we normalize covariates using history alone. Each copied covariate patch reads all future patches of that covariate and forecast queries read the copies, so even $W=1$ exposes the full scenario. At $W=0$, each branch's covariate queries read the shared history and its own future patches.

\paragraph{Measuring the response.}
Two models can agree on one path yet respond differently to changes in the scenario. To isolate this response, we center forecasts across scenarios at each horizon and quantile. With $r$ and $\tilde r$ denoting the centered forecasts of the original and adapted models, the \emph{response error} is $D=\|\tilde r-r\|_1/\|r\|_1$ for $r\ne0$. It bounds the relative error in pairwise differences by $2D$ in aggregate (Appendix~\ref{app:setup}). Since $D$ ignores shifts common to all scenarios, we also evaluate accuracy under the observed covariates. In practice, one can \emph{screen} windows by measuring $D$ on past inputs or a few current paths, keeping full attention if none meets the tolerance.

\subsection{Training with a Shared Prefix}
\label{sec:training}

\paragraph{Fine-tuning under the mask.}
Restricting attention can reduce accuracy, so we fine-tune under the mask from the pretrained weights. Let $q_{\theta,\tau}$ and $\bar q_\tau$ denote the forecasts of the masked model and the frozen original model (the teacher) at quantile level $\tau$ in normalized units. With pinball loss $\rho_\tau(u)=\max\{\tau u,(\tau-1)u\}$, we minimize
\begin{equation}
\mathcal{L}(\theta) = \mathbb{E}\Bigl[\rho_\tau\bigl(y-q_{\theta,\tau}\bigr) + \lambda\bigl(q_{\theta,\tau}-\bar{q}_\tau\bigr)^2\Bigr],
\label{eq:finetune}
\end{equation}
averaged over quantiles and target entries. The first term fits the outcome $y$ and the second matches the teacher. We use either term alone or both together (Appendix~\ref{app:finetune}).

\paragraph{Learning from several outcomes per history.}
A simulator can provide outcomes for $K$ interventions on one history. Let $\mathcal L_k$ be scenario $k$'s contribution to the batch loss, including its weight in the batch average. By the chain rule, each shared state receives the sum of the gradients from all branches that use it, $\sum_k \partial\mathcal L_k/\partial h_t^\ell$. We can therefore combine these contributions before backpropagating through the shared layers. With dropout disabled, a single backward pass through the prefix recovers the loss and gradients of $K$ separate copies up to floating-point rounding.

\section{FlashBranch}
\label{sec:execution}

Sharing the history reduces computation, but each branch still needs to access it during attention. As shown in Figure~\ref{fig:visibility}c, each branch reads $P-W$ shared tokens and $W+L$ private tokens, including its recent window. Depending on the model, attention within each branch can be bidirectional, as in Chronos-2, or causal, as in TimesFM 3.0.

\paragraph{Cost of sharing.}
Since the prefix is stored once, each layer needs $M+K(W+L)$ KV entries per head. With bidirectional attention and all queries active, the number of visible query--key pairs is
\begin{equation}
M^2 + K(W+L)(P+L).
\label{eq:visible-pairs}
\end{equation}
A recent window ($M=P$) incurs the $P^2$ cost once. It uses fewer pairs than full attention ($K(P+L)^2$) when $K(P-W)(P+L)>P^2$. In contrast, truncation uses just $K(W+L)^2$ pairs but discards earlier observations.

Running FlashAttention~\cite{dao2022FlashAttentionFastMemoryEfficient} separately for each branch can reload the same prefix many times. Cascade attention~\cite{juravsky2024HydragenHighThroughput,ye2024CascadeInferenceMemory,ye2025FlashInferEfficientCustomizable,yao2025DeFTDecodingFlash} processes queries from several branches together over the prefix, then combines prefix and branch outputs $o_h,o_b$ with log-sum-exp normalizers $s_h,s_b$ in the weighted average
\begin{equation}
o=\frac{w_h o_h+w_b o_b}{w_h+w_b},\quad w_i=\exp(s_i-\max(s_h,s_b)).
\label{eq:merge}
\end{equation}
This merge reads both outputs and needs a separate kernel launch even when each branch adds just one query.

\paragraph{FlashBranch.}
We implement FlashBranch in the FA-4 codebase~\cite{zadouri2026FlashAttention4Algorithm}, fusing both reads in its kernel for Hopper GPUs. A query tile can span several short branches, so we load each prefix tile once for the group and apply one online softmax across all visible keys. In Chronos-2, for example, hundreds of four-token scenarios share a 513-token history under isolation.

FlashBranch supports two layouts. The \emph{packed layout} places branches after the prefix, as in PathFM and Chronos under isolation. General mask interfaces~\cite{wang2025FlashMaskEfficientRich,dong2025FlexAttentionProgrammingModel} support this layout. Since branches have equal length, each query tile computes the KV tiles it visits directly, and the backward pass assigns one block per KV tile to accumulate its gradients (Appendix~\ref{app:shapes}).

The \emph{cached layout} reads prefix KV in place, as in autoregressive decoding~\cite{ye2024ChunkAttentionEfficientSelfAttention,pan2025FastTreeOptimizingAttention}. We use it for TimesFM 3.0 and recent windows in Chronos-2, Chronos-3 and Timestral. Either layout lets all branches read a single copy of the prefix, whether the keys and values are packed together or cached separately.

\begin{figure}[!t]
\centering
\includegraphics{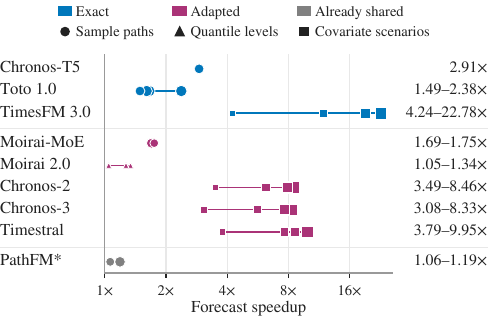}
\caption{Forecast speedup over Independent for $K>1$ where both methods fit (Appendix~\ref{app:setup}). Shapes give the branch type (Figure~\ref{fig:branches}) and larger markers more branches. $^\ast$PathFM already shares history, so we compare with its official batching.}
\label{fig:overview}
\end{figure}

\section{Evaluation}
\label{sec:evaluation}

To separate sharing from fusion, we compare FlashBranch with \emph{Independent}, which processes each branch with its own history copy, and \emph{Two-pass}, which shares history but merges two attention outputs. The \emph{official implementation} uses its own batching and preprocessing. We measure warm median latency and peak memory on one H100 for 1 to 1024 branches. We report scaled quantile loss (SQL) on 100 fev-bench tasks for Moirai and the 30 with known future covariates for scenarios. Simulations provide ground truth for measuring counterfactual \emph{effect error} (Appendix~\ref{app:simulators}).

\subsection{Checking Dependencies and Numerical Equivalence}
\label{sec:exactness}

\paragraph{Testing the predicted dependencies.} In all nine models, varying the branch input changes history states only where predicted (Table~\ref{tab:exactness}). For TimesFM 3.0, we also test the predicted boundary of 62 shareable patches out of 64. On 390 electricity cases, changing which scenario supplies the shared patches leaves every forecast unchanged with 62 patches but alters all of them with 63, by a median 2.1\% for demand and 21.6\% for prices in relative $\ell_2$ distance. The predicted boundary is thus exact.

\paragraph{Numerical equivalence.} In FP32, shared outputs match references within $2.0\times10^{-6}$ in relative $\ell_2$ except for Toto's teacher-forced means ($4.1\times10^{-4}$). Chronos gradients under isolation match within $4.5\times10^{-6}$ (Appendix~\ref{app:exactness}).

\begin{figure*}[t]
\centering
\includegraphics{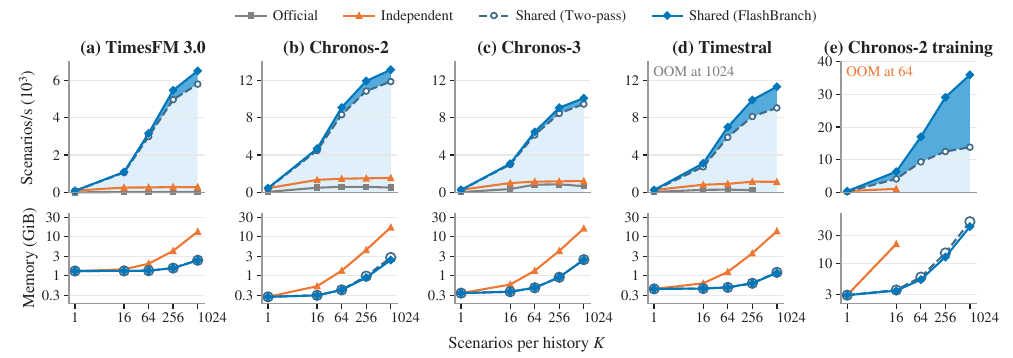}
\caption{Throughput (top) and peak GPU memory (bottom). Darker shading shows the gain from fusion. (a)--(d) Forecasts span 64 steps after 8192 observations. We share 254 of 256 patches in TimesFM 3.0 and use $W=64$ in Chronos and $W=16$ in Timestral. (e)~Training uses eight histories of 2048 observations per step under isolation. Throughput counts all $8K$ scenarios.}
\label{fig:scaling}
\end{figure*}

\subsection{Speed and Memory}
\label{sec:reuse-eval}\label{sec:partition-eval}\label{sec:efficiency-eval}\label{sec:kernel-eval}

\paragraph{Sampling and multi-quantile decoding.}
More branches help amortize the cost of encoding history (Figure~\ref{fig:overview}). On eight series, Chronos-T5 gains $2.91\times$ with 256 samples and Moirai 2.0 gains $1.05\times$ with nine quantile branches. Peak memory falls by a factor of 2.1--8.4 across four models (Table~\ref{tab:reuse}). In PathFM, FlashBranch gains $1.19\times$ at fixed batch size and fits 32 series of 512 paths in one pass (1.44~s vs.\ 5.21~s officially, Table~\ref{tab:pathfm}).

\paragraph{Partitioning in TimesFM 3.0.} Sharing all but two patches gives Two-pass a $20.3\times$ speedup over Independent at 8192 observations and 1024 synthetic scenarios. Fusion brings this to $22.8\times$ (Figure~\ref{fig:scaling}a). On 390 electricity cases with 64 paths each (Appendix~\ref{app:exactness}), FlashBranch speeds up demand forecasts by $7.7\times$ and price forecasts by $16.2\times$.

\paragraph{Decoupling for scenario-based forecasting.}
Recent windows preserve most of the sharing (Figure~\ref{fig:scaling}b--d). At 1024 scenarios and $W=64$, Chronos-2 and Chronos-3 gain $8.5\times$ and $8.3\times$ over Independent. Chronos-2 reduces peak memory from 17.1 to 2.5~GiB and is $25.6\times$ faster than its official pipeline. Timestral gains $10\times$ at $W=16$, where its official pipeline runs out of memory. Isolation ($W=0$) shortens Chronos branches from 68 tokens to four and raises the Chronos-2 and Chronos-3 speedups to $91\times$ and $84\times$ at a cost in accuracy (Section~\ref{sec:scenario-eval}).

\paragraph{The benefit of fusion.}
Fusion benefits short branches most because more of them fit in one query tile. For 1024 scenarios under isolation, fusion speeds up Chronos-2 by $2.3\times$ over Two-pass (15.5 to 6.7~ms). At $W=64$, Two-pass reduces latency from 659.7 to 86.2~ms and fusion saves another 9.6\% of this time.

To test whether specializing for shared prefixes helps, we compare against a tuned general mask kernel, FlashMask-4. FlashBranch speeds up attention by $1.10$--$1.45\times$ in inference and $1.07$--$1.30\times$ in packed training (Table~\ref{tab:kernels}). The median gain on 36 held-out shapes is $1.05\times$. FlashBranch reduces full forecast time by 0.7--1.5\% in TimesFM and 3.2--5.4\% in Timestral (Appendix~\ref{app:shapes}). Sharing saves the most work when many short branches reuse a long history.

\subsection{Forecast Accuracy after Model Adaptation}
\label{sec:scenario-eval}

\begin{table}[!t]
\centering\small
\caption{Relative SQL (pretrained full attention $=1$). Bar length shows the increase above 1 on a common scale. The six stress tests show the largest increases under isolation after public fine-tuning of Chronos-2 (three seeds, SD $<0.013$).}
\label{tab:window}
\definecolor{sqlnear}{HTML}{87E0BB}
\definecolor{sqlmid}{HTML}{FFE4A1}
\definecolor{sqlhigh}{HTML}{FF9E96}
\newcommand{\windowcell}[1]{%
  \pgfmathsetlengthmacro{\barwidth}{max(0,#1-1)*31pt}%
  \pgfmathtruncatemacro{\shadepct}{min(200,round(280*max(0,#1-1)))}%
  \ifnum\shadepct<100 \edef\sqlfill{sqlmid!\shadepct!sqlnear}%
  \else \edef\sqlfill{sqlhigh!\number\numexpr\shadepct-100\relax!sqlmid}\fi
  \makebox[22.5pt][l]{\rlap{\color{\sqlfill}\rule[-1.3pt]{\barwidth}{8pt}}\hfill #1}}
\setlength{\tabcolsep}{1.1pt}
\begin{tabular*}{\linewidth}{@{\extracolsep{\fill}}lrrrrr@{}}
\toprule
& \multicolumn{5}{c}{Window size $W$ (history tokens)} \\
\cmidrule(l){2-6}
Model & 0 & 4 & 16 & 64 & 256 \\
\midrule
\input{figures/tables/window.tex} 
\bottomrule
\end{tabular*}
\end{table}

\paragraph{Fixed normalization.}
Fixing the statistics changes the model's inputs, so we check multi-step tasks. SQL rises by 0.01\% in Moirai 2.0 (28 tasks) and 2.35\% in Moirai-MoE (66). Two tasks drive the latter increase. Grouping paths by scale at each step removes most of this increase, bringing the ratio to 1.0014 (Appendix~\ref{app:sampling}).

\begin{figure*}[!t]
\centering
\includegraphics{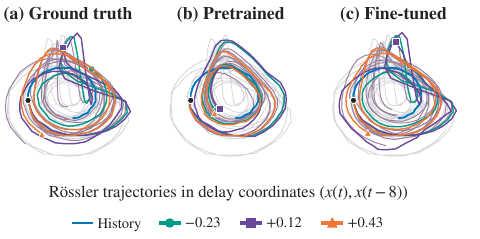}\hfill%
\includegraphics{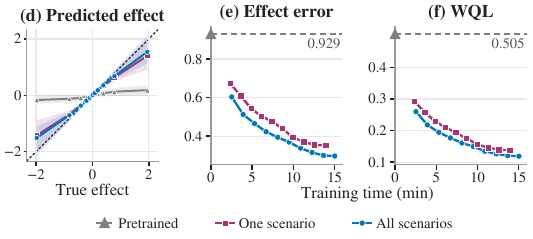}
\caption{Chronos-3 on chaotic systems (512 observations). (a)--(c) Eight R\"ossler paths share the initial state (black dot). Markers show endpoints near the quartiles of mean forcing. (d) Mean and interquartile range of effects in history standard deviations (12 equal-count bins, 300 cases, three seeds). (e,f) Seed means and ranges under isolation. Horizontal dashed lines mark pretrained errors.}
\label{fig:curves}
\end{figure*}

\paragraph{Recent windows.}
Recent windows recover much of the accuracy lost to isolation (Table~\ref{tab:window}). Isolation raises SQL by 12.0\% in Chronos-2, 11.8\% in Chronos-3 and 33.3\% in Timestral. If we also block direct access to future patches, Timestral ignores the scenario and its gap widens to 53\%. Just 16 patches restore its mean SQL. In Chronos-2, $W=64$ cuts the gap to 0.7\% and closes it on the six stress tests. In Chronos-3, $W=256$ cuts it to 3.8\%.

\paragraph{Response to future covariates.}
SQL evaluates forecasts only under the observed covariates, so we test responses to alternative scenarios on 200 simulated systems with known lagged effects. In Chronos-2, isolation raises effect error from 0.150 to 0.689 and lowers the response slope from 1.02 to 0.31. The window restores most of the response, reaching 0.183 error and a slope of 0.94 at $W=64$. In Timestral it also preserves the response better than truncation at similar latency (Appendix~\ref{app:simulators}).

\paragraph{Sharing versus truncation.}
Sharing retains older observations that truncation drops. We compare them on the 14 tasks where Chronos-2 reuses over half the history at $W=64$. Since we observe the outcome of only one scenario per history, we use the model's response under full attention as our reference. We time and score 64 paths per history (870 histories, up to 8192 observations). On eight electricity tasks, Timestral's P90 error (90th percentile of $D$ over histories) is 1--6\% at $W=16$ versus 33--110\% for 768-hour truncation at similar latency (Table~\ref{tab:joint}). Across all 14 tasks it runs $4.5$--$10.2\times$ faster than full attention with less than 0.7\% change in SQL per task (Table~\ref{tab:paired}).

Encoding the window in the shared pass also matters because it lets earlier tokens read recent observations. In Timestral, this lowers P90 error on all 14 tasks, from 9.3\% to 5.1\% on average for 1.7\% more time. In both Chronos models, doing so lowers mean SQL (Appendix~\ref{app:window}).

\paragraph{Choosing a window.}
The window needed to preserve scenario responses varies by model and task. Wider windows adapt more history tokens to each scenario but reduce reuse. On the GFC12 load task, raising $W$ from 64 to 256 in Chronos-2 cuts P90 error from 84\% to 9\% with a $1.7\times$ speedup (Appendix~\ref{app:window}). After fine-tuning, P90 error against fine-tuned full attention is 22--25\% at $W=256$ but 106--114\% at $W=64$ (Table~\ref{tab:public}).

To choose a window without labels, we use full attention as a reference at the preceding origin. We time two window sizes as well as truncation and full attention, then select the fastest with P90 error at most 10\%. Timestral selects $W=16$ on 12 tasks and full attention on two. All 14 meet the cap at test time ($3.71\times$ net speedup, Table~\ref{tab:selection}). Chronos-2 exceeds it on three, and Chronos-3 keeps full attention. Screening eight of 64 paths per history keeps P90 error below 10\% on all 14 tasks in Chronos-2 and Timestral, with net speedups of $1.14\times$ and $2.89\times$ (Appendix~\ref{app:selection}).

\paragraph{Fine-tuning.}
Since wider windows cost more per forecast, we fine-tune with a short window. On public data, a frozen Chronos-2 teacher narrows the isolation gap from 12.0\% to 5.0\% (9.8\% without a teacher). At $W=64$ the gap falls to 0.1\% (Table~\ref{tab:window}), and relative SQL on the 14 long-history tasks improves from 1.015 to 0.997 (Appendix~\ref{app:window}).

When task data are available, we can instead adapt directly to the six stress tests (Table~\ref{tab:target}). Compared with pretrained full attention, the fine-tuned window model lowers SQL by 11\% in Chronos-2 and 2.9\% in Timestral and narrows Chronos-3's gap from 14.9\% to 4.1\%. The shared model matches fine-tuned full attention to three decimals in Timestral and comes within 4.7\% and 6.0\% in the Chronos models.

\subsection{Learning from Multiple Scenarios}
\label{sec:training-eval}

Each observed history has only one outcome. Simulators, in contrast, supply outcomes for several interventions on that history. We can therefore test whether sharing lets us learn their effects more accurately at the same cost.

\paragraph{Training on more scenarios per step.}
\begin{table}[!t]
\centering\small
\caption{Chronos-3 at matched cost with 32 histories per update. We train on one or all scenarios per history. Bold marks the lowest error ($\pm$ SD, three seeds). See Appendix~\ref{app:simulators} for the metrics.}
\label{tab:downstream}
\setlength{\tabcolsep}{1.5pt}
\begin{tabular*}{\linewidth}{@{\extracolsep{\fill}}lrrrr@{}}
\toprule
& \multicolumn{2}{c}{Full attention} & \multicolumn{2}{c}{Prefix isolation} \\
\cmidrule(lr){2-3}\cmidrule(l){4-5}
Metric & One & All & One & All \\
\midrule
\multicolumn{5}{@{}l}{\emph{Tumor growth (11 treatments)}} \\
Effect error & 0.132\sd{0.002} & 0.118\sd{0.002} & 0.134\sd{0.000} & \textbf{0.116}\sd{0.003} \\
nRMSE (\%) & 0.067\sd{0.002} & 0.061\sd{0.003} & 0.067\sd{0.001} & \textbf{0.060}\sd{0.003} \\
\addlinespace
\multicolumn{5}{@{}l}{\emph{Chaotic systems (512 steps, 8 forcings)}} \\
Effect error & 0.339\sd{0.004} & 0.364\sd{0.003} & 0.351\sd{0.003} & \textbf{0.297}\sd{0.003} \\
WQL & 0.134\sd{0.003} & 0.144\sd{0.002} & 0.137\sd{0.001} & \textbf{0.119}\sd{0.001} \\
\addlinespace
\multicolumn{5}{@{}l}{\emph{Chaotic systems (2048 steps, 8 forcings)}} \\
Effect error & 0.300\sd{0.004} & 0.413\sd{0.001} & 0.304\sd{0.000} & \textbf{0.264}\sd{0.005} \\
WQL & 0.121\sd{0.001} & 0.163\sd{0.001} & 0.123\sd{0.002} & \textbf{0.109}\sd{0.000} \\
\bottomrule
\end{tabular*}
\end{table}

Backpropagating once through 2048 observations cuts Chronos-2 update time from 118 to 20.2~ms for 16 scenarios (Figure~\ref{fig:scaling}e). Against tuned FlashMask-4, FlashBranch speeds up full updates by $1.43$--$1.50\times$ at $K=16$ and $1.13\times$ at $K=64$, where Independent runs out of memory (Appendix~\ref{app:shapes}).

\paragraph{Learning intervention effects.}
At matched update cost, more scenarios improve Chronos-3's effect estimates (Table~\ref{tab:downstream}). Before training, effect errors are 1.013 on tumor growth and 0.929 on chaotic systems (512 steps), close to 1 for predicting no effect. With 32 histories per update, sharing all scenarios reduces error by 13--15\% relative to one under isolation and by 12.2--12.5\% relative to one under full attention. The model distinguishes trajectories under different forcings (Figures~\ref{fig:curves} and~\ref{fig:chaotic}).

\begin{table}[!t]
\caption{Timestral on 1000 GEFCom2014 paths. Higher ratings (mean $\pm$ SD) are better. We report median latency.}
\label{tab:gefcom}
\centering\small
\setlength{\tabcolsep}{1.7pt}
\begin{tabular*}{\linewidth}{@{\extracolsep{\fill}}lrrrr@{}}
\toprule
Method & Hours & Rating & Latency (ms) & Peak (GiB) \\
\midrule
Full attention & 512 & 0.4260\sd[0.0000]{0.0002} & 258 & 2.66 \\
Full attention & 8192 & 0.4925\sd[0.0000]{0.0005} & 1034 & 11.36 \\
\midrule
\multicolumn{5}{@{}l}{\emph{Recent window ($W=16$)}} \\
Independent & 8192 & 0.4926\sd[0.0000]{0.0005} & 1032 & 13.95 \\
Two-pass & 8192 & 0.4925\sd[0.0000]{0.0005} & 282 & 2.65 \\
FlashBranch & 8192 & 0.4925\sd[0.0000]{0.0005} & 258 & 2.65 \\
\bottomrule
\end{tabular*}
\end{table}

\paragraph{Allocating the training budget.}
We can instead spend the same budget on more distinct histories. With 512 steps, 256 histories with one scenario each match 32 with eight (0.296 vs.\ 0.297, Table~\ref{tab:sweep}). At 2048 steps, encoding each new history costs more, so sharing allows more updates and reduces error by 9.9\% over the best single-scenario batch.

\subsection{Case Study
}
\label{sec:case}

Grid operators plan under uncertain weather, which calls for many forecasts. The top GEFCom2014 load entry used 800 temperature paths for the first 48 hours and the runner-up used 1000 for the month~\cite{hong2016ProbabilisticEnergyForecasting}. For each month of 2011, we simulate 1000 temperature paths from past observations at 25 weather stations. We average Timestral's conditional distributions over these paths~\cite{gaillard2016AdditiveModelsRobust} and score 99 quantiles of hourly load. Using 1000 rather than 100 paths reduces Monte Carlo variance by 90\%.

On three ensembles of 1000 paths per month, FlashBranch matches the rating of full attention over 8192 hours at the latency of 512-hour truncation (Table~\ref{tab:gefcom}). Its rating of 0.4925 also exceeds those of isolation (0.4496) and the mean temperature path (0.4684). Only two of 21 teams scored higher on the provisional leaderboard (Appendix~\ref{app:peak}). Screening once in January selects $W=16$ for all three ensembles. This keeps response error below 5.4\% for the next 11 months, with a $2.62\times$ net speedup.

Capacity planning also needs the scenario with the highest peak. The window identifies a highest-peak path under full attention in 30 of 33 ensembles, versus 13 for truncation, counting ties. On GFC12 it does so in 101 of 110 cases (Figure~\ref{fig:case}, Appendix~\ref{app:peak}). Keeping more history thus helps identify the peak-demand scenario.

\section{Related Work}

\paragraph{Prefix sharing in language models.}
Causal attention keeps prompt states independent of what follows, so language models reuse them across requests~\cite{kwon2023EfficientMemoryManagement,zheng2024SGLangEfficientExecution}, decoding branches~\cite{yao2025DeFTDecodingFlash} and training samples~\cite{zhu2026MergeBranchEfficient,gai2026DualKVSharedPrompt,liu2025PrefixGrouperEfficient}. Attention kernels avoid reloading the shared keys and values~\cite{juravsky2024HydragenHighThroughput,ye2024CascadeInferenceMemory,ye2024ChunkAttentionEfficientSelfAttention,ye2025FlashInferEfficientCustomizable,pan2025FastTreeOptimizingAttention,wang2026CoDecPrefixSharedDecoding,yi2026PATAcceleratingLLM}. In TSFMs, however, the history can depend on the branch.

\paragraph{Efficient inference for TSFMs.}
Sundial~\cite{liu2025SundialFamilyHighly} and PathFM~\cite{yao2026PathFMFastGenerative} share history across samples because noise enters after encoding, and domain-specific models in finance~\cite{shi2026KronosFoundationModel} and power outages~\cite{zhu2026OutageDiTGenerativeFoundation} can also reuse it. Other work reuses states across forecast origins with rolling KV caches~\cite{zhang2026RollingKVCaches} or on edge devices~\cite{pichler2026TimeSeriesFoundation}. We derive when sharing is exact across branch types in 14 TSFMs and enable it when history attends to future covariates.

\paragraph{Forecasting with future covariates.}
Unlike earlier forecasters~\cite{lim2021TemporalFusionTransformers,arango2025ChronosXAdaptingPretrained}, Chronos-2 and Timestral let the history attend to known future covariates, which improves accuracy but prevents sharing. Our recent window recovers most of this gain with a shared history. Beyond accuracy, future covariates allow models to answer what-if questions that arise in scenario-based planning~\cite{cheng2026GenerativeModelsDecisionmaking}. While forecasts are commonly evaluated under observed covariates~\cite{shchur2026FevBenchRealisticBenchmark}, recent work also considers interventions~\cite{ashok2026WhatIfBenchBenchmarking}. Learning their effects benefits from several interventions per history, which sharing handles in one backward pass.

\section{Limitations and Conclusion}

This work has several limitations. First, FlashBranch requires equal branch lengths, as in forecasts over a common horizon. Second, a recent window lets future covariates update only the last $W$ history tokens. When a scenario changes older history representations, screening may widen the window or keep full attention, so less history is shared. Lastly, since real data reveal only one outcome per history, we only evaluate counterfactuals in simulations and leave real interventions to future work.

Sharing in TSFMs depends on which branch inputs reach each history state, not on causal attention. A recent window lets each scenario reinterpret recent observations while sharing earlier history and preserving the response. FlashBranch speeds up inference by up to $23\times$ over independent execution. One history can thus serve many forecasts at inference time and many interventions during training.

\clearpage
\ifdefined\ispreprint
\section*{Acknowledgment}

The project is partially supported by the U.S. Department of Energy Advanced Grid Modeling Program under Grant DE-OE 0000875.
We thank the NVIDIA Academic Grant Program for providing H100 GPU computing resources through NVIDIA Brev.

\else
\section*{Impact Statement}
This paper presents work whose goal is to advance the field of Machine Learning. There are many potential societal consequences of our work, none of which we feel must be specifically highlighted here.
\fi

\section*{AI Use Statement}
OpenAI Codex and Anthropic Claude assisted with literature search, implementation of the experiments, and revision of the manuscript. The authors reviewed all code, results and text and take full responsibility for them.

\bibliography{references}
\bibliographystyle{icml2027}

\newpage
\appendix
\onecolumn
\setcounter{table}{0}
\setcounter{figure}{0}
\renewcommand{\thetable}{A\arabic{table}}
\renewcommand{\thefigure}{A\arabic{figure}}
\renewcommand{\theHtable}{appendix.\arabic{table}}
\renewcommand{\theHfigure}{appendix.\arabic{figure}}
\setlength{\intextsep}{9pt plus 2pt minus 2pt}
\setlength{\textfloatsep}{12pt plus 2pt minus 2pt}
\setlength{\floatsep}{10pt plus 2pt minus 2pt}
\section{Method and Evaluation Details}

\subsection{Proof of Proposition~\ref{prop:max}}
\label{app:equivalence}
\begin{proof}
Fix the common inputs and parameters and discard nodes with no path to a forecast. In topological order, each node unreachable from branch inputs has only parents with the same property. Induction gives identical values across branches, so reusing them preserves every forecast.

Conversely, every retained history state $v\notin\mathcal S^\star$ lies on a path from a branch input to a forecast. For two branches differing at this input, let each operation on the path transmit that difference and ignore its other inputs. Sharing $v$ then makes two different forecasts equal. Thus the graph alone guarantees no further reuse.
\end{proof}

\paragraph{An example of an unused state.}
Chronos-2 predicts from the final states of future tokens, so the proof discards the final history states. Earlier history states can still affect predictions through later layers. We therefore vary the first layer in which history queries can attend to future keys. On lagged systems (Appendix~\ref{app:simulators}), allowing these connections only in the last layer leaves effect error at 0.689, as under isolation. Restoring them from layer 8 onward lowers the error to 0.380, from layer 4 to 0.229 and from the first layer to 0.150.

\FloatBarrier

\subsection{Benchmarks and Timing}\label{app:setup}

We evaluate Chronos-T5 Base, Toto Open Base 1.0, PathFM-125M, Moirai-MoE 1.0-R Base, Moirai 2.0-R Small, TimesFM 3.0, Chronos-2 (120M), Chronos-3 Small and Timestral-209M (Table~\ref{tab:models}). We scale quantile loss by seasonal naive error~\cite{shchur2026FevBenchRealisticBenchmark} and take geometric means of SQL ratios to the original model. Moirai uses univariate series of up to 1680 observations with BF16 autocast. For accuracy we use the official FP32 Chronos pipelines with cross-learning and the official Timestral forecaster unless noted. In Table~\ref{tab:window}, patches span 16 steps in Chronos and 32 in Timestral. GFC12, GFC14 and GFC17 are fev-bench load tasks from the Global Energy Forecasting Competitions (GEFCom) of 2012, 2014 and 2017, and EPF denotes electricity price forecasting. Our case study instead follows the original GEFCom2014 competition with month-long forecasts, so it shares its source data with GFC14. Throughout the appendix, Full denotes full attention.

\paragraph{Response error.} Decisions often depend on the difference between two scenarios. We relate $D$ to the error in these differences averaged over all pairs. For centered forecasts $z$, let $A(z)=\sum_{i,j}\|z_i-z_j\|_1$ over scenario pairs. Since $Kz_i=\sum_j(z_i-z_j)$, the triangle inequality gives $K\|z\|_1\le A(z)\le 2K\|z\|_1$. Thus $A(\tilde r-r)/A(r)\le 2D$ for nonzero response. At $D=10\%$, mean absolute error in pairwise differences is at most 20\% of Full's mean absolute difference.

\paragraph{Timing.} We match inputs, weights, masks, normalization, precision and CUDA Graph settings across implementations. Figure~\ref{fig:overview} reports median warm latency on synthetic inputs ($K>1$). In Table~\ref{tab:reuse}, horizons are 64 (Chronos-T5), 384 (Toto), 256 (Moirai-MoE, 64 at length 1680) and 512 (Moirai 2.0). We fix Moirai statistics and keep Moirai-MoE's expert routing. End-to-end timings include KV copies for Independent and tokenization and host--GPU transfers for Chronos-T5.

PathFM uses official batching at 128 and 512 paths (Table~\ref{tab:pathfm}). Scenario forecasts follow Figure~\ref{fig:scaling}a--d with one target, one known covariate and $K=16,64,256,1024$. We time ten synchronized BF16 graph replays from GPU inputs. Two-pass uses default FA-4 tiles for windows. Chronos uses fused RMSNorm and block-diagonal group attention, plus cached rotary embeddings in Chronos-2. Chronos-3 runs without cross-learning, symmetric averaging or upsampling. Official timings include host-to-GPU transfers except for Timestral. Peak memory includes graph capture. We profile five eager calls for GPU and attention time (Tables~\ref{tab:reuse} and~\ref{tab:pathfm}).

\FloatBarrier

\subsection{Simulators}\label{app:simulators}

We fix initial states and noise so that only the intervention varies. For lagged and chaotic systems, each input holds independent $\mathcal N(0,1)$ draws for durations sampled uniformly from 8 to 63 steps.

\begin{itemize}[leftmargin=*,topsep=2pt,itemsep=2pt,parsep=0pt]
\item \textbf{Lagged responses.} Each covariate $u_j$ drives a lagged response $z_j$ starting at $z_{j,0}=0$.
\[
 z_{j,t}=a_j z_{j,t-1}+(1-a_j)b_j u_{j,t-d_j}, \qquad
 y_t=\sum_j z_{j,t}+A\sin(2\pi t/24)+\epsilon_t .
\]
We draw $a_j$ and $d_j$ uniformly from $[0.8,0.98]$ and $\{0,\ldots,8\}$. The gains $b_j$, amplitude $A$ and noise $\epsilon_t$ are zero-mean Gaussian with standard deviations 1, 0.5 and 0.1. Training uses one to three covariates. We test 200 new systems with two covariates, 2048 observations and eight 64-step scenarios.

\item \textbf{Tumor growth.} We use the simulator of \citet{geng2017PredictionTreatmentResponse}. To confound treatment with tumor size~\cite{bica2020EstimatingCounterfactualTreatment,melnychuk2022CausalTransformerEstimating}, we assign each dose during the 55 observed steps with probability \mbox{$\operatorname{sigmoid}(\gamma(\bar d/13-1/2))$}, where $\gamma=10$ and $\bar d$ is mean tumor diameter over the last 15 steps. For 1000 test patients, we compare no treatment with one dose of chemotherapy (5 units) or radiotherapy (2~Gy) at one of five future steps, giving 11 plans.
\item \textbf{Forced chaotic systems.} We simulate $\dot{\mathbf{x}}=F(\mathbf{x})+g\,u(t)\mathbf e_j$ and observe $x$. The input $u(t)$ drives $\dot x$ in Lorenz, $\dot y$ in R\"ossler and $\ddot x$ in Duffing. We draw the parameters and gain uniformly for each history, so dynamics vary across cases.
\begin{center}
\small
\begin{tabular}{@{}lccccc@{}}
\toprule
System & \multicolumn{3}{c}{Parameter ranges} & Gain $g$ & Sample interval \\
\midrule
Lorenz & $\sigma\in[9,11]$ & $\rho\in[26,30]$ & $\beta\in[2.4,2.9]$ & $[4,10]$ & 0.05 \\
R\"ossler & $a\in[0.15,0.25]$ & $b\in[0.15,0.25]$ & $c\in[5,6.5]$ & $[0.5,1.5]$ & 0.2 \\
Duffing & $\delta\in[0.25,0.35]$ & $\gamma\in[0.4,0.55]$ & $\omega\in[1.1,1.3]$ & $[0.2,0.5]$ & 0.1 \\
\bottomrule
\end{tabular}
\end{center}
For Duffing, $\ddot x=x-x^3-\delta\dot x+\gamma\cos\phi+g\,u(t)$ with $\dot\phi=\omega$. We use ten RK4 substeps per sample and 1000 burn-in samples at $u=0$. Each history has eight 64-step scenarios. Noise is Gaussian (SD 2\% of history SD). We draw 10,000 or 50,000 training cases and 300 test cases. One test trajectory diverges at 2048 steps, leaving 299 cases.
\end{itemize}

We subtract the first scenario from each alternative so that outcomes and median forecasts measure the same contrasts. \emph{Effect error} is the sum of absolute errors in these differences divided by the sum of absolute true differences. We average ratios over cases, except for tumor growth where we pool cases before division. We regress predicted on true effects through the origin to obtain the \emph{response slope}. We also report weighted quantile loss (WQL) for chaotic systems and tumor volume RMSE as a percentage of maximum volume (nRMSE).

\paragraph{Lagged responses at matched latency.} To test whether Timestral benefits from retaining older observations, we compare its $W=16$ window with truncations to $\{512,1024,1536,1920\}$ steps. Keeping 1536 steps comes closest in latency (4.29 vs.\ 4.36~ms). Both methods recover a similar response slope (0.985 for truncation and 0.983 for the window, versus 0.988 for Full), but the window reduces effect error from 0.211 to 0.183, close to Full's 0.181.

\FloatBarrier

\subsection{Fine-Tuning}\label{app:finetune}

\paragraph{Public data.} All fine-tuning uses AdamW on all parameters, no weight decay, gradient clipping at norm 1 and cosine decay after 200 warm-up steps. For public fine-tuning we exclude fev-bench sources. We mix multivariate (50\%) and univariate (30\%) series from the public Chronos collection~\cite{ansari2024ChronosLearningLanguage} with simulated lagged responses (20\%). We sample one target and up to six covariates per multivariate series, each covariate known in advance with probability 0.7. Over 20,000 updates, horizons are uniform over $\{16,32,64,128,256\}$. Chronos-2 uses 32 histories of 512, 1024 or 2048 steps, learning rate $2\times10^{-5}$ and $\lambda=1$ with the teacher (Equation~\eqref{eq:finetune}). Chronos-3 uses batches of 32, 8 and 4 at 2048, 8192 and 16384 steps. For both Chronos-3 masks we use only the teacher loss at $5\times10^{-6}$.

\paragraph{Simulated data.} Chronos-3 uses pinball loss, 32 histories per update by default, learning rate $5\times10^{-6}$, BF16 autocast and no dropout (Appendix~\ref{app:chaotic}). We sample uniformly without replacement so each update covers distinct scenarios per history. Horizons are five for tumor growth and 16, 32 or 64 with probabilities 0.2, 0.2 and 0.6 for chaotic systems.

\paragraph{Task data.} We train for 1000 updates before the first cutoff and encode categories from past targets alone. Chronos-2 and Timestral use 32 windows of up to 8192 steps (Timestral sees up to 32768 at test time). Chronos-3 uses eight windows of up to 32768 steps. Following its pipeline, we upsample histories of at most 1024 steps by repeating each step four times. For each model and mask, we choose the loss and learning rate ($10^{-8}$ to $10^{-4}$) minimizing geometric mean validation SQL across six tasks. Chronos-2 uses pinball loss at $10^{-6}$ with full attention, $3\times10^{-5}$ under isolation and $3\times10^{-7}$ with the window. Chronos-3 uses pinball loss at $10^{-8}$ with full attention and the teacher loss at $10^{-6}$ under both other masks. Timestral uses pinball loss at $10^{-5}$ with full attention and the window and at $3\times10^{-5}$ under isolation.

\FloatBarrier

\subsection{Official Implementations}
\label{app:official}
Table~\ref{tab:models} uses \texttt{chronos} v3.0.0 and the Git commits in parentheses. Toto 1.0~\cite{cohen2025TimeDifferentObservability} (1d3e1c9) caches ten paths per input by default. Lag-Llama (df7531a)~\cite{rasul2023LagLlamaFoundationModels} disables caching by default. Chronos-T5~\cite{ansari2024ChronosLearningLanguage} copies encoder outputs per sample. PathFM (8a3a42c) packs paths behind one history. In uni2ts (cfd46d4), Moirai 1.1~\cite{woo2024UnifiedTrainingUniversal} attends to future covariates and Moirai-MoE re-encodes each path after one step. Beyond one decoding block, Chronos-Bolt, Chronos-3 and Moirai 2.0~\cite{liu2025Moirai20When} append forecasts at selected quantiles to the history and then pool the resulting forecasts to obtain the next block.

TimesFM (918df02) caches KV per scenario in 2.5~\cite{das2024DecoderonlyFoundationModel,google2025TimesFM} and batches four scenarios in 3.0. Chronos-2 defaults to 256 series (128 scenarios with one target and one covariate). TiRex-2 (2148b89)~\cite{podest2026TiRex2GeneralizingTiRex} and Timestral (a534bdb) also batch scenarios.

We exclude settings that produce only one branch from Table~\ref{tab:models}. Timer~\cite{liu2024TimerGenerativePretrained}, FlowState~\cite{graf2026FlowStateSamplingRateEquivariant} and zero-shot TTM~\cite{ekambaram2024TinyTimeMixers} with its exogenous mixer disabled produce one forecast without future covariates. Toto 2.0~\cite{khwaja2026Toto20Time} describes future covariates, but its released code does not yet support them.

\FloatBarrier

\section{Additional Results}
\subsection{Numerical Equivalence}\label{app:exactness}

\begin{table}[!htb]
\centering\small
\caption{Relative $\ell_2$ differences across branches (history, in percent) and against matched references (outputs and gradients, as fractions). TimesFM 3.0 separates the first 62 patches from the last two. Checks use FP32 except for PathFM (BF16).}
\label{tab:exactness}
\setlength{\tabcolsep}{3pt}
\begin{tabular*}{\linewidth}{@{\extracolsep{\fill}}lrrllr@{}}
\toprule
& \multicolumn{2}{c}{History (\%)} & \multicolumn{3}{c}{Shared vs.\ reference} \\
\cmidrule(lr){2-3}\cmidrule(l){4-6}
Model & Original & Modified & Quantity & Reference & Outputs \\
\midrule
Chronos-T5 & 0 & -- & Sample paths & Original, same seed & 0 \\
Toto 1.0 & 0 & -- & Teacher-forced means & Uncached & $4.1\times10^{-4}$ \\
PathFM & 0 & -- & Sample paths & Packed, same noise & $9.5\times10^{-4}$ \\
\addlinespace
Moirai-MoE & 0.635 & 0 & Distribution means & Fixed normalization & $2.3\times10^{-7}$ \\
Moirai 2.0 & 0.383 & 0 & Quantiles & Fixed normalization & $1.8\times10^{-7}$ \\
TimesFM 3.0 & 0 / 25.5 & -- & Target quantiles & Independent & $2.0\times10^{-6}$ \\
\addlinespace
Chronos-2 & 8.25 & $1.7\times10^{-5}$ & Quantiles & Same mask & $1.4\times10^{-7}$ \\
Chronos-3 & 14.5 & $9.5\times10^{-5}$ & Quantiles & Same mask & $2.1\times10^{-7}$ \\
Timestral & 2.22 & 0 & Quantiles & Same mask ($W=1$) & $7.1\times10^{-7}$ \\
\midrule
\multicolumn{3}{@{}l}{Training under prefix isolation} & Reference & \multicolumn{1}{r}{Gradients} & Outputs \\
\multicolumn{3}{@{}l}{Chronos-2} & Separate history copies & \multicolumn{1}{r}{$1.1\times10^{-6}$} & $2.6\times10^{-7}$ \\
\multicolumn{3}{@{}l}{Chronos-3} & Separate history copies & \multicolumn{1}{r}{$4.5\times10^{-6}$} & $9.7\times10^{-7}$ \\
\bottomrule
\end{tabular*}
\end{table}

\paragraph{Perturbation test.} We vary the continuation, noise or scenario after 2048 observations (512 for Chronos-T5) and take the maximum relative $\ell_2$ difference over layers (block inputs for PathFM). History states agree in Chronos-T5, Toto and PathFM and at the second decoding step in both Moirai models with fixed statistics. Only the last two TimesFM patches change. Under isolation, differences in Chronos-2, Chronos-3 and Timestral match those between repeats of one scenario.

\paragraph{Execution.} In Toto, small differences at one step can change subsequent samples. We first hold the paths fixed to isolate the effect of execution, then sample freely to assess forecast quality. Table~\ref{tab:exactness} compares Two-pass with an uncached FP32 run. On 414 M4 Hourly series, we forecast the last 256 steps from 448 observations using 128 BF16 paths. Given identical paths, FlashBranch and Independent differ by at most 0.12\% in patch means and 1.83\% in mixture parameters. With free sampling, the mean absolute WQL difference at quantiles 0.1, 0.5 and 0.9 is smaller across methods ($9.3\times10^{-6}$, three paired seeds) than across Independent seeds ($4.1\times10^{-5}$).

For TimesFM we check sorted quantiles on 390 electricity cases (290 demand, 100 price) with 2048 hours and four paths. At 8192 hours and 64 paths, we compare both BF16 implementations with an FP32 Independent reference. BF16 Independent and FlashBranch have the same median response error (1.25\%). Their P90 errors (2.19\% and 2.06\%) differ by less than 0.20 percentage points on every task. Comparing the two BF16 implementations directly gives a P90 error of 2.38\%.

For the window models in Table~\ref{tab:joint}, we check whether execution changes the measured P90 error. Switching from Independent to FlashBranch changes pooled P90 error against Full by less than 0.07 percentage points. FlashBranch against Independent gives P90 errors of 0.88\% for Chronos-2, 1.43\% for Chronos-3 and 1.19\% for Timestral.

We also check the truncation baseline because compiled and official BF16 Timestral forecasts differ by up to 4.8\% in relative $\ell_2$ on EPF with 768 hours of history. Using official FP32 forecasts for this truncation changes SQL by at most 0.26\% and P90 error by at most 0.67 percentage points.

Sharing does not increase the gradient error from BF16 training. We compare both implementations with FP32 under isolation (four scenarios, no dropout). Relative errors for Independent and FlashBranch are both 0.093 in Chronos-2 and 0.039 and 0.036, respectively, in Chronos-3.

\FloatBarrier

\subsection{Sampling and Multi-Quantile Decoding}
\label{app:sampling}

\paragraph{Multi-step decoding.} Fixed statistics matter only after branches diverge at the end of the first block (64 steps in Moirai 2.0, 16 in Moirai-MoE). On longer horizons SQL stays within 1\% on 27 of 28 and 59 of 66 tasks, respectively (ratios of 0.9993 and 1.0155 across all 100 tasks).

To test whether sampling more paths offsets the loss from fixing the statistics, we draw 1000 Moirai-MoE paths. SQL improves over the original 100 paths on 61 of 66 longer tasks, but two large increases raise the geometric mean by 1.5\%.

\begin{table}[!htb]
\centering\small
\caption{BF16 sampling and multi-quantile decoding (median $\pm$ SD over five calls). Independent uses the faster of scaled dot-product attention (SDPA) and FA-4 ($^\ast$). Only official Moirai updates statistics. Dashes mark unavailable results. OOM denotes out of memory.}
\label{tab:reuse}
\setlength{\tabcolsep}{1.5pt}
\begin{tabular*}{\linewidth}{@{\extracolsep{\fill}}lrrrrrrrrrrr@{}}
\toprule
& \multicolumn{4}{c}{Latency (ms)} & \multicolumn{2}{c}{Speedup over} & \multicolumn{3}{c}{Attention (ms)} & \multicolumn{2}{c}{Peak (GiB)} \\
\cmidrule(lr){2-5}\cmidrule(lr){6-7}\cmidrule(lr){8-10}\cmidrule(l){11-12}
Series $\times$ $K$ & Official & Indep. & Two-pass & FlashBranch & Indep. & Official & Indep. & Two-pass & FlashBranch & Indep. & FlashBranch \\
\midrule
\input{figures/tables/reuse.tex} 
\bottomrule
\end{tabular*}
\end{table}

\paragraph{Grouping paths by scale.} Since additional samples leave a large gap on two tasks, we allow the statistics to vary across groups of Moirai-MoE paths. At each step we sort 100 paths by scale. Groups of ten share median location and scale. This couples paths but cuts relative SQL from 3.98 to 1.045 on \texttt{boomlet\_1062} and 1.19 to 1.000 on \texttt{boomlet\_285}. The 66-task ratio falls from 1.0235 to 1.0014.

Sampling 100 paths on 64 synthetic series (1680 observations, 64 steps) takes 134~ms with fixed statistics, 546~ms with grouping (8.2~GiB) and 6603~ms originally. Only the first two use CUDA Graphs and grouped matrix multiplication.

\paragraph{Sharing and fusion.} Chronos-T5 lets us measure how much of the speedup comes from sharing alone. For eight series with 256 samples each (Table~\ref{tab:reuse}), sharing cross-attention KV with SDPA cuts latency from 1293 to 448~ms, close to FlashBranch's 444~ms. PathFM already shares history, so we compare attention implementations at fixed batch size before packing all paths into one batch (Table~\ref{tab:pathfm}).

\begin{table}[!htb]
\centering\small
\captionsetup{width=.74\linewidth}
\caption{PathFM forecasts 480 steps from 8192 observations on 32 series (512 paths, median $\pm$ SD over five calls). At 128 paths the first two rows take 660 and 621~ms (Figure~\ref{fig:overview}).}
\label{tab:pathfm}
\setlength{\tabcolsep}{5pt}
\begin{tabular}{@{}lrrrr@{}}
\toprule
Method & Latency (ms) & GPU (ms) & Attention (ms) & Peak (GiB) \\

\midrule
Official & 5214\sd[000]{51} & 2650 & 1217 & 4.6 \\
Batched, FlashBranch & 4391\sd[000]{52} & 1482 & 45.0 & \textbf{4.0} \\
Packed, dense mask & OOM\nosd[000] & -- & -- & -- \\
Packed, block-sparse FA-4 & 1510\sd[000]{12} & 1086 & 95.3 & 57.0 \\
Packed, FlashBranch & \textbf{1444}\sd[000]{3} & \textbf{1042} & \textbf{41.8} & 57.0 \\
\bottomrule
\end{tabular}
\end{table}

\FloatBarrier

\subsection{Attention Kernels}
\label{app:shapes}

\paragraph{Tile indices.} Write $p=P-W$ for the prefix length. With token indices starting at zero, token $i\ge p$ belongs to branch $k(i)=1+\lfloor(i-p)/(W+L)\rfloor$. Each query tile visits every KV tile intersecting the prefix or its branches once. In bidirectional attention, query $i$ sees key $j$ if $j<p$ or if $i,j\ge p$ and $k(i)=k(j)$.

\paragraph{Packed backward pass.} In packed multi-head attention, FlashBranch assigns each KV tile to one block, which accumulates $dK,dV$ without atomics, whereas DualKV~\cite{gai2026DualKVSharedPrompt} uses atomic updates for causal prompt gradients. Prefix tiles scan all queries, while other tiles scan only their branches. We sum $dQ$ across KV tiles and schedule the prefix blocks first if they can all run together in a single wave.

\begin{table}[!htb]
\centering\small
\captionsetup{width=.68\linewidth}
\caption{BF16 latency ($\mu$s) for 1024 scenarios in Chronos-2, 128 paths in PathFM and 256 in Toto 1.0. For this kernel comparison, Independent uses precomputed copies of the prefix KV.}
\label{tab:kernels}
\setlength{\tabcolsep}{6pt}
\begin{tabular}{@{}lrrrrr@{}}
\toprule
& \multicolumn{3}{c}{Forward} & \multicolumn{2}{c}{Forward and backward} \\
\cmidrule(lr){2-4}\cmidrule(l){5-6}
Kernel & Chronos-2 & PathFM & Toto 1.0 & Chronos-2 & PathFM \\
\midrule
\input{figures/tables/kernels.tex} 
\bottomrule
\end{tabular}
\end{table}

Table~\ref{tab:kernels} uses one H100 (PyTorch 2.15.0, CUDA 13.2), 12 heads of dimension 64 and prepared masks and KV layouts (median of nine rounds of 50 graph replays). Chronos-2 has two series, 513 history tokens and 64, 256 or 1024 four-token branches. PathFM has 32 series, 512 history tokens and 32, 128 or 512 branches of length 31. Both use bidirectional attention. Toto has 32 series, 128 shared keys and 64, 256 or 1024 paths with one query and four private keys each. We check all seven training kernels against FP32 gradients before timing both passes together.

\paragraph{Tile selection.} Larger query tiles can serve more branches per load, but leave fewer blocks to run in parallel. On 15 packed and 30 decoding shapes (head dimension 64), untuned FlashBranch reaches $1.00$--$1.28\times$ FlashMask-4 throughput for bidirectional attention and $0.81$--$0.89\times$ for decoding. After tuning, FlashBranch is $1.18\times$ faster than FlashMask-4 on Toto 1.0 with 256 paths (Table~\ref{tab:kernels}). Based on the number of query tiles per streaming multiprocessor, we choose $192\times64$ or $128\times64$ for packed inference and $64\times128$ or $128\times128$ for decoding.

To test whether the gains extend beyond the model configurations in Table~\ref{tab:kernels}, we compare both kernels on 36 held-out packed shapes that vary in batch size (2--32), prefix length (257--4097), branch count (32--192), branch length (2--16), head dimension (64 or 128) and mask (causal or bidirectional). Both kernels tune $128\times64$ and $128\times128$ tiles over four rounds of 50 replays. In six fresh rounds FlashBranch is faster on 34 shapes (median $1.05\times$, range $0.99$--$1.12\times$).

We also time complete forecasts with the models in Figure~\ref{fig:scaling}a,d with 64, 256 and 1024 paths. We rotate the execution order over four tuning and six test rounds of three replays. FlashMask-4 (commit \texttt{daa1a9d}) uses the same tiles and prepared masks. Its timing includes packing the shared and branch KV into one sequence. FlashBranch reads them separately with $64\times128$ or $128\times128$ tiles, saving 0.7--1.5\% of median GPU time in TimesFM and 3.2--5.4\% in Timestral.

For Chronos-2 we measure the entire training update, including the optimizer. We tune forward tiles ($128\times64$ or $128\times128$) and include host dispatch (Figure~\ref{fig:scaling}e). Across two runs at $K=16$, median update times range from 20.9 to 21.8~ms for FlashBranch and from 29.9 to 32.6~ms for FlashMask-4. At $K=64$ the corresponding times are 30.3 and 34.3~ms. Both kernels use the same peak memory (3.46~GiB at $K=16$ and 5.35~GiB at $K=64$).

\FloatBarrier

\subsection{Recent Windows}\label{app:window}

\paragraph{Attention masks.} To let each scenario update recent observations without changing their temporal positions, we copy the last $W$ embeddings into $R_k$. At each layer the shared pass reads $[X',R]$ and branch $k$ reads $[X',R_k]$ in parallel. Both keep the padding mask and attend across series at each patch position.

The same window requires different masks across models. Timestral normalizes known covariates using history alone even at $W=P$. Within each covariate, history tokens attend bidirectionally, and the branch tokens $[R_k,B_k]$ attend to $[X',R_k,B_k]$. Targets and past-only series use causal attention. Forecast queries read $[X',R_k]$ and attend causally within their block. At $W=0$, known covariate queries also read $B_k$. Targets can read covariates but not vice versa.

In Chronos, $W=64$ covers 63 patches and a register token, and the final layer skips window queries whose outputs are unused. Chronos-3 adds two default text tokens and a frame token to $P$. We exclude these three when reporting history reuse. Following the official implementation, we pool observed patches after temporal attention in the series phase. In the final layer, we pool the layer inputs instead.

When the window spans the full history, Chronos should recover the original model. With four scenarios and 1008, 2048 or 8192 observations, $W=P$ matches official FP32 forecasts within $6.5\times10^{-6}$ and gradients within $5.7\times10^{-6}$ (relative $\ell_2$).

Because Timestral still normalizes covariates from history alone, we check against the official implementation with matching masks. At $W=16$ (2048 observations, two covariates, five scenarios, 64 steps), all 21 quantiles agree in FP32 and BF16. Against dense FP32, relative errors are $1.21\times10^{-7}$ for shared FP32 and $8.65\times10^{-4}$ for shared BF16, compared with $8.62\times10^{-4}$ for dense BF16 on the same inputs.

\begin{table}[!t]
\centering\small
\caption{Pretrained forecasts on 64 paths. P90 error is the 90th percentile of $D$ against full attention (Full). Relative response is Full's median ratio of centered to original $\ell_1$ norms. Bold marks the lowest SQL. If Full wins outright, we underline the best alternative.}
\label{tab:joint}
\setlength{\tabcolsep}{1.5pt}
\begin{tabular*}{\linewidth}{@{\extracolsep{\fill}}llrrrrrrrrrrrr@{}}
\toprule
& & \multicolumn{4}{c}{SQL} & \multicolumn{4}{c}{Median latency (ms)} & Rel.\ response & \multicolumn{3}{c}{P90 error (\%)} \\
\cmidrule(lr){3-6}\cmidrule(lr){7-10}\cmidrule(lr){11-11}\cmidrule(l){12-14}
Model & Task & Full & Short & Longer & Shared & Full & Short & Longer & Shared & (\%) & Short & Longer & Shared \\
\midrule
\input{figures/tables/longtask.tex} 
\bottomrule
\end{tabular*}
\end{table}

\begin{table}[!htb]
\centering\small
\caption{Timestral on 14 tasks (870 histories, 64 paths each). Both methods recompute 16 patches per branch. Only Keep retains them in the shared pass. Speedup uses unrounded Full and Keep times. Net speedup includes screening at the preceding origin.}
\label{tab:paired}
\setlength{\tabcolsep}{2.4pt}
\begin{tabular*}{\linewidth}{@{\extracolsep{\fill}}lrrrrrrrrrrcr@{}}
\toprule
& & \multicolumn{2}{c}{Relative SQL} & \multicolumn{2}{c}{P90 error (\%)} & \multicolumn{3}{c}{Latency (ms)} & \multicolumn{2}{c}{Paired time (ms)} & \multicolumn{2}{c}{Screened} \\
\cmidrule(lr){3-4}\cmidrule(lr){5-6}\cmidrule(lr){7-9}\cmidrule(lr){10-11}\cmidrule(l){12-13}
Task & Cases & Keep & Omit & Keep & Omit & Full & Keep & Speedup & Keep & Omit & Choice & Net speedup \\
\midrule
\input{figures/tables/window-pairs.tex} 
\bottomrule
\end{tabular*}
\end{table}

\paragraph{Accuracy and scenario response.} We compute $D$ per series and origin over 64 paths, nine quantiles and all forecast steps. For each of 14 tasks, P90 error pools all series at the last 20 origins (10 for GFC12), one horizon apart.

On electricity tasks we pair the observed covariate path with 63 past weeks (GFC) or days (EPF). Of 8192 hours, Shared recomputes 1008 in Chronos ($W=64$) or 512 in Timestral ($W=16$). Short keeps only those hours. To approximate Shared's latency, Longer takes 1392 hours for GFC and 1200 for EPF in Chronos and 768 in Timestral. Full and truncations use dense FA-4. We time one warm compiled BF16 replay per case from GPU inputs to quantiles without cross-learning, symmetric averaging or upsampling.

Lower SQL on the recorded path need not imply a closer response to alternative paths. In Chronos-2, Short improves on Shared in SQL on seven of eight tasks but has higher P90 error on five. On GFC12, P90 error is 84\% for Shared and 71\% for Longer. Widening the window to 256 tokens reduces it to 9\% in 21.7~ms, compared with 36.6~ms for Full.

Since $D$ divides by the magnitude of Full's response, Table~\ref{tab:joint} also reports its size relative to the forecast. The median exceeds 1\% on all eight tasks. Sharing reduces peak memory from 1.04--1.83 to 0.44--0.55~GiB.

\FloatBarrier
A fixed window leaves more of a long history available for reuse. We average $\max(0,P-W)/P$ over histories and then tasks using default contexts. Across the 14 long-history tasks, Chronos-2 reuses 87.4\% at $W=64$ and Timestral reuses 97.8\% at $W=16$. On the six stress tests in Table~\ref{tab:window} (all 30 tasks in parentheses), mean reuse is 50.9\% (44.5\%) for Chronos-2 and 68.3\% (53.4\%) for Chronos-3 at $W=64$, and 70.3\% (55.7\%) for Timestral at $W=16$.

For Timestral, $W=16$ covers the entire history on ten tasks. To check accuracy where substantial reuse is possible, we examine the 17 tasks with more than half the history shared. On this subset, the window brings relative SQL from 1.426 under isolation to 1.000, matching Full on average.

Although every branch recomputes the recent window, the shared pass retains $R$ so that earlier tokens can attend to recent observations. At $W=64$, keeping $R$ lowers SQL on 20 of 30 tasks in Chronos-2 and 23 in Chronos-3. Omitting it gives SQL ratios of 1.023 and 1.094 relative to Full.

We measure the cost of retaining $R$ by alternating Keep and Omit on the same Timestral inputs (Table~\ref{tab:paired}). Keeping $R$ adds 1.7\% latency on average (geometric mean) and lowers mean P90 error by 4.2 percentage points (95\% CI 3.3--5.5). We resample origins within tasks with equal task weights over 10,000 draws.

\begin{table}[!htb]
\centering\small
\captionsetup{width=.80\linewidth}
\caption{Chronos-2 after public fine-tuning (three seeds). We average median latency over tasks. P90 error compares responses with pretrained Full or Full fine-tuned with the same seed.}
\label{tab:public}
\setlength{\tabcolsep}{3.1pt}
\begin{tabular}{@{}lrrrrrrrrrr@{}}
\toprule
& & \multicolumn{3}{c}{SQL} & \multicolumn{3}{c}{P90 error vs.\ pretrained Full (\%)} & \multicolumn{3}{c}{P90 error vs.\ fine-tuned Full (\%)} \\
\cmidrule(lr){3-5}\cmidrule(lr){6-8}\cmidrule(l){9-11}
Mask & Latency (ms) & GFC12 & GFC14 & GFC17 & GFC12 & GFC14 & GFC17 & GFC12 & GFC14 & GFC17 \\
\midrule
\input{figures/tables/public.tex} 
\bottomrule
\end{tabular}
\end{table}

\paragraph{Model size and fine-tuning.} The benefit of a recent window extends across all five Chronos-3 sizes (25M--1.5B). On 30 tasks, $W=64$ narrows the SQL gap to Full from 9.3--13.5\% under isolation to 3.1--6.1\%.

Public fine-tuning has different effects in the two Chronos models. For Chronos-3 Small, the 30-task gaps widen from 11.8\% to 14.5\% under isolation and from 5.4\% to 9.8\% with the window. On the 14 long-history tasks at $W=64$, pretrained Small and Chronos-2 achieve relative SQL of 1.106 and 1.015 with default settings. Fine-tuning brings Chronos-2 to 0.997.

To check whether the improvement in SQL extends to scenario responses, we first use lagged systems with known effects (Appendix~\ref{app:simulators}). Fine-tuned Chronos-2 at $W=64$ approaches fine-tuned Full (effect error 0.093 vs.\ 0.087, slope 1.02 vs.\ 1.01). For real demand we observe only one outcome per history. Because fine-tuning can itself change the response, we evaluate 290 demand cases against Full fine-tuned with the same seed (Table~\ref{tab:public}). $W=64$ is $4.9\times$ faster with lower SQL on all three tasks, but $W=256$, which spans all training histories, follows the response of fine-tuned Full more closely in all nine task--seed pairs.

\FloatBarrier

\subsection{Choosing a Window}\label{app:selection}

\paragraph{Screening with labels.} To assess the trade-off between speed and response fidelity when past outcomes are available, we time Full, Short, Shared and Wider ($4W$) at four prior origins on eight electricity tasks, varying the P90 cap and allowing at most 5\% higher SQL (Table~\ref{tab:selection}). We then add six other tasks. For Air Quality (four pollutants, 5120 hours, 63 prior weeks on a daily grid) we forward-fill inputs and score observed values. Five ENTSO-E and Solar tasks use 8192 steps and 63 past paths one horizon apart. Horizons are 96 steps for subhourly data, 168 for hourly load and air quality and 24 for hourly solar.

\begin{table}[!htb]
\centering\small
\caption{Window selection with and without labels. Net speedup includes screening. Violations count tasks or blocks over the SQL or P90 cap. The middle and bottom panels use a 10\% P90 cap. In the bottom panel, Full counts blocks that retain full attention and Shift measures the relative $\ell_1$ change in scenario means.}
\label{tab:selection}
\setlength{\tabcolsep}{2pt}
\begin{tabular*}{\linewidth}{@{\extracolsep{\fill}}lrrrrrrrrr@{}}
\toprule
& \multicolumn{4}{c}{Four labeled origins (24 pairs)} & \multicolumn{3}{c}{Test performance} & \multicolumn{2}{c}{Speedup} \\
\cmidrule(lr){2-5}\cmidrule(lr){6-8}\cmidrule(l){9-10}
P90 cap & Full & Short & Shared & Wider & Rel.\ SQL & Max P90 & Violations & Test & Net \\
\midrule
\input{figures/tables/selection.tex} 
\bottomrule
\end{tabular*}
\par\smallskip
\begin{tabular*}{\linewidth}{@{\extracolsep{\fill}}lrrrrrrrrrrrr@{}}
\toprule
& Labeled & \multicolumn{6}{c}{One unlabeled origin (14 tasks)} & \multicolumn{5}{c@{}}{Per history (870 cases)} \\
\cmidrule(lr){2-2}\cmidrule(lr){3-8}\cmidrule(l){9-13}
Model & Net & Screen (s) & Full & Rel.\ SQL & Max P90 & Violations & Net & Shared & Rel.\ SQL & Max P90 & Violations & Net \\
\midrule
Timestral & $2.15\times$ & 7.59 & 2 & 1.001 & 9.8\% & 0 & $3.71\times$ & 817 & 1.001 & 8.9\% & 0 & $2.89\times$ \\
Chronos-2 & $1.00\times$ & 5.34 & 1 & 0.999 & 16.5\% & 3 & $1.40\times$ & 763 & 0.999 & 8.3\% & 0 & $1.14\times$ \\
Chronos-3 & $0.69\times$ & 6.71 & 14 & 1.000 & 0.0\% & 0 & $0.90\times$ & 76 & 1.000 & 15.3\% & 1 & $0.80\times$ \\

\bottomrule
\end{tabular*}
\par\smallskip
\begin{tabular*}{\linewidth}{@{\extracolsep{\fill}}llrrrrrrrr@{}}
\toprule
& & \multicolumn{2}{c}{54 blocks} & 14 tasks & \multicolumn{2}{c}{Relative SQL} & \multicolumn{2}{c}{Worst task} & Speedup \\
\cmidrule(lr){3-4}\cmidrule(lr){5-5}\cmidrule(lr){6-7}\cmidrule(lr){8-9}\cmidrule(l){10-10}
Model & Rule & Full & Violations & Violations & Mean & Max & P90 & Shift P90 & Net \\
\midrule
\input{figures/tables/screening.tex}

\bottomrule
\end{tabular*}
\end{table}

\paragraph{Screening without labels.} Since Full supplies a reference response before outcomes are observed, we can select a window without labels. At the 10\% cap, one unlabeled origin reproduces all 27 choices made with four labeled origins across the eight electricity tasks, Air Quality and three models. Across all 14 tasks, Chronos-2 exceeds the cap on GFC14 (16.5\%), GFC17 (12.0\%) and ENTSO-E 15m (10.1\%). We report geometric mean net speedups over tasks.

To test whether each new task needs its own screen, we transfer the choices from Air Quality to the five ENTSO-E and Solar tasks. Screening each task separately reduces violations from four to one across 15 model--task pairs, with a net speedup of $1.49\times$ versus $2.47\times$ when the choices are transferred.

As new observations arrive, a window that worked at the first origin may no longer preserve the response. We therefore repeat screening every five origins. We forecast with Full and time all four options at the start of each block, then use the fastest option within the cap for the next four origins. We score those four origins (696 cases) and time all five.

Compared with a fixed short window, screening lowers the worst task P90 error in all three models. Timestral achieves a $2.29\times$ net speedup with SQL within 0.7\% of Full on every task.

For Timestral, the initial choice already meets the cap in 53 of 54 blocks on the same held-out origins. Over all 870 cases, screening once gives relative SQL of 1.0007. We also resample origins within tasks as in Appendix~\ref{app:window}. Only the P90 error interval for Air Quality spans the 10\% cap (7.7--12.4\%).

\paragraph{Screening each history.} Because histories within a task can differ in sensitivity to the scenario, we also test each history on eight evenly spaced paths. We use $W=256$ for Chronos or 16 for Timestral when Full's response is nonzero and $D\le10\%$ on these paths. Otherwise we use Full. We alternate the timing order of screening and Full, including both probes, selection and all 64 forecasts in the screening time.

Compared with always using the window, screening reduces the worst task P90 error from 23.3\% to 8.3\% in Chronos-2 and from 11.1\% to 8.9\% in Timestral. Among shared histories alone, the corresponding values are 9.1\% and 9.4\%, with 13 and 10 individual errors above 10\%. To isolate the value of choosing \emph{which} histories to share, we select the same number at random within each task. The median over 10,000 draws is three tasks over the cap for Chronos-2 and one for Timestral, compared with none for either model after screening.

For retail sales, the scenarios specify promotion schedules. We test whether a single screening decision for each series remains useful over several weeks. On Favorita, Timestral forecasts 28 days from 1280 days of sales and promotion counts under the observed schedule and 63 past schedules a week apart. We select once per series using eight paths at a prior origin and keep the choice for ten subsequent origins. We use $W=16$ for 25 of 64 series and Full for the rest.

Across 593 cases with nonzero responses, P90 error falls from 19.7\% with a fixed window to 8.2\% with screening. Choosing 25 series at random gives 12.4\% (median of 10,000 draws). P90 error is 13.0\% on the 250 selected cases alone, so the overall result reflects both selection and fallback to Full. Including the time spent screening each series, Timestral achieves a net speedup of $1.10\times$ across all 640 cases, with SQL 0.07\% above Full.

\FloatBarrier

\subsection{Training}
\label{app:chaotic}

Table~\ref{tab:target} compares how the three models adapt to the six stress tests. We then use simulated interventions to study how best to allocate a fixed training budget across histories and scenarios.

\begin{table}[!htb]
\centering\small
\caption{SQL on six stress tests at matched origins. We take the geometric mean over tasks, then the mean $\pm$ SD over three seeds. $W=64$ in Chronos and 16 in Timestral. Bold marks each stage's best SQL. We underline the best shared option if Full wins outright.}
\label{tab:target}
\setlength{\tabcolsep}{1pt}
\begin{tabular*}{\linewidth}{@{\extracolsep{\fill}}lllrrrrrrr@{}}
\toprule
& & & \multicolumn{3}{c}{Electricity load} & \multicolumn{3}{c}{Retail sales} & \\
\cmidrule(lr){4-6}\cmidrule(lr){7-9}
Model & Weights & Mask & GFC12 & GFC14 & GFC17 & Rohlik & Rossmann & Favorita & Mean \\
\midrule
\input{figures/tables/target.tex} 
\bottomrule
\end{tabular*}
\end{table}

\paragraph{Chronos-3.} Since the cost of an update depends on how many histories and scenarios it includes, we match training budgets using the mean time of 1000 eager updates. Timing includes sampling and excludes setup, data generation and saves. The budgets are 218~s for tumor growth (10,000 cases) and, for chaotic systems (50,000 cases), 760~s at 512 steps and 1018~s at 2048. For tumor growth, training on one and all scenarios takes 2370 and 1700 updates under full attention and 2360 and 2000 under isolation. Table~\ref{tab:sweep} lists the updates for chaotic systems. At 2048 steps, eight-scenario Full and the batch of 256 histories each use four microbatches per update.

We measure the savings from sharing at a fixed mask and batch size. Under isolation, each update uses two microbatches of 16 histories. With eight forcings and 2048 observations, sharing cuts the update time from 624 to 183~ms and peak memory from 44.7 to 8.8~GiB. Only FlashBranch can process all 32 histories at once, reducing the update time to 120~ms at 14.6~GiB.

\begin{table}[!htb]
\centering\small
\captionsetup{width=.83\linewidth}
\caption{Chronos-3 on chaotic systems at matched update cost (mean $\pm$ SD over three seeds). Reduction is the drop in effect error from each row to the bold row at the same history length.}
\label{tab:sweep}
\begin{tabular}{@{}lrrrrrrr@{}}
\toprule
Mask & Histories & $K$ & Updates & Effect error & WQL & Slope & Reduction (\%) \\
\midrule
\multicolumn{8}{@{}l}{\emph{512 observed steps}} \\
Prefix isolation & 32 & 1 & 7500 & 0.351\sd{0.003} & 0.137\sd{0.001} & 0.51\sd[0.00]{0.01} & 15.5 \\
Prefix isolation & 32 & 2 & 7900 & 0.318\sd{0.002} & 0.125\sd{0.001} & 0.56\sd[0.00]{0.01} & 6.7 \\
Prefix isolation & 32 & 4 & 7500 & 0.312\sd{0.003} & 0.124\sd{0.003} & 0.58\sd[0.00]{0.00} & 4.8 \\
Prefix isolation & 256 & 1 & 3700 & 0.296\sd{0.004} & 0.117\sd{0.000} & 0.62\sd[0.00]{0.00} & $-0.4$ \\
Full attention & 32 & 1 & 8100 & 0.339\sd{0.004} & 0.134\sd{0.003} & 0.53\sd[0.00]{0.00} & 12.5 \\
Full attention & 32 & 8 & 3760 & 0.364\sd{0.003} & 0.144\sd{0.002} & 0.49\sd[0.00]{0.01} & 18.5 \\
\addlinespace[1pt]
\textbf{Prefix isolation} & 32 & 8 & 8000 & 0.297\sd{0.003} & 0.119\sd{0.001} & 0.60\sd[0.00]{0.00} & -- \\
\midrule
\multicolumn{8}{@{}l}{\emph{2048 observed steps}} \\
Prefix isolation & 32 & 1 & 8900 & 0.304\sd{0.000} & 0.123\sd{0.002} & 0.61\sd[0.00]{0.01} & 13.3 \\
Prefix isolation & 64 & 1 & 5700 & 0.293\sd{0.008} & 0.120\sd{0.003} & 0.63\sd[0.00]{0.01} & 9.9 \\
Prefix isolation & 256 & 1 & 1460 & 0.349\sd{0.000} & 0.137\sd{0.001} & 0.56\sd[0.00]{0.01} & 24.4 \\
Full attention & 32 & 1 & 9100 & 0.300\sd{0.004} & 0.121\sd{0.001} & 0.62\sd[0.00]{0.00} & 12.2 \\
Full attention & 32 & 8 & 1460 & 0.413\sd{0.001} & 0.163\sd{0.001} & 0.45\sd[0.00]{0.01} & 36.1 \\
\addlinespace[1pt]
\textbf{Prefix isolation} & 32 & 8 & 8000 & 0.264\sd{0.005} & 0.109\sd{0.000} & 0.69\sd[0.00]{0.01} & -- \\
\bottomrule
\end{tabular}
\end{table}

Table~\ref{tab:sweep} compares allocating a fixed budget to more distinct histories or to more scenarios per history. Relative to the best single-scenario batch, the reduction in effect error rises from $-0.4\%$ at 512 steps to 9.9\% at 2048. After averaging seeds, we resample the same histories for both methods within each system (10,000 draws). The 95\% intervals at the two history lengths are $[-2.6,1.6]\%$ and $[7.4,12.3]\%$.

To separate the effect of the attention mask from the benefit of fitting more updates into the budget, we train both models on eight forcings with 512 observations. Under isolation, training raises the response slope from 0.05 to 0.60. At 8000 updates, Full gives slightly lower effect error than isolation (0.290 vs.\ 0.297), and the mean predictions differ by less than 0.011 history SDs in each outer bin of Figure~\ref{fig:curves}d. Within the same time budget, Full completes 3760 updates. Sharing lets the model complete all 8000 updates and reduces effect error from 0.364 to 0.297.

Figure~\ref{fig:curves}e,f compares learning curves at equal elapsed time, averaging the time to each checkpoint over seeds. This includes data generation and excludes checkpoint saves. Within the time taken by each single-scenario run, shared training completes 6400--7200 updates and reduces effect error from 0.351 to 0.305.

\begin{figure}[!htb]
\centering
\includegraphics[width=.80\linewidth]{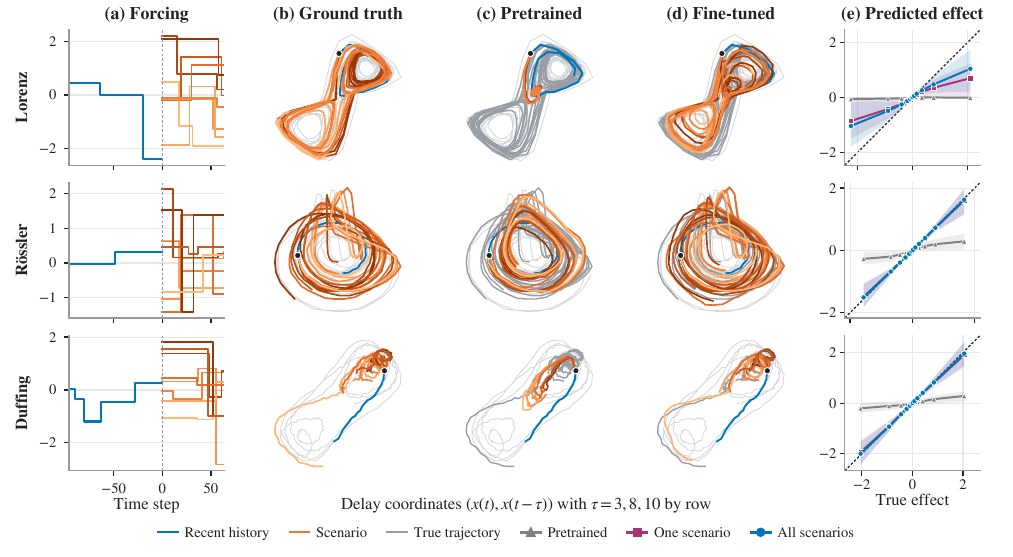}
\caption{Chronos-3 under eight forcings (512 observations). (a)--(d) Median-error cases for one run trained on all scenarios. Darker orange indicates higher mean forcing. (e) Effects over 100 cases per system and three seeds, as in Figure~\ref{fig:curves}d.}
\label{fig:chaotic}
\end{figure}

Figure~\ref{fig:curves}a--c uses the R\"ossler case from Figure~\ref{fig:chaotic}. We rank its eight paths by mean forcing and mark the paths nearest the 25th, 50th and 75th percentile ranks.

Models trained with either mask underestimate large effects, so we examine how the response changes over the forecast horizon. On Lorenz, the slope with eight shared scenarios falls from 0.85 over steps 1--16 to 0.28 over steps 49--64. Full shows a similar decline, ending at 0.31, while training on a single scenario yields a final slope of 0.17.

\paragraph{Chronos-2.} Figure~\ref{fig:scaling}e shows how update time scales with the number of scenarios. It times the compiled model and loss, clipping and AdamW with BF16 autocast (GPU inputs). Each of eight histories has one target, two covariates and a 64-step horizon. We rotate the execution order across three rounds of 30 updates. FlashBranch matches Independent at $K=1$ and is $1.51\times$ faster than Two-pass at $K=16$. The speedup over Two-pass grows to $2.6\times$ at $K=1024$.

\FloatBarrier

\subsection{Weather Case Study}\label{app:peak}

\paragraph{GEFCom2014.} We adapt the temperature simulator of \citet[Section~3.2]{dordonnat2016GEFCom2014ProbabilisticElectric}. Each station's deviations from 31-day smoothed normals follow an autoregression (order 1--7 by AIC). To preserve spatial dependence, we jointly resample residuals from the same or adjacent months, then apply monthly profiles and average over 25 stations.

To obtain a single load distribution for each hour, we interpolate the 21 quantiles for each path linearly with flat tails and invert the mean CDF. The competition rating averages $1-\mathcal L/\mathcal L_{\rm bench}$ for pinball loss $\mathcal L$ on tasks 4--15 with weights increasing from 1 for the first task to 12 for the last.

Timestral forecasts each month in one decoding block without symmetric averaging or nonnegative clipping. To separate the stability of the forecasts from their average score, we vary only the weather draws across 24 ensembles at $W=16$. We average Monte Carlo variance over 8760 hours for each load quantile. Increasing the sample count from 100 to 1000 reduces variance by 90\% at the 0.99 quantile and by the same proportion on average across all 99 quantiles. The mean rating changes little, from 0.4912 on the first 100 paths to 0.4919 on all 1000.

Table~\ref{tab:gefcom} reports mean annual ratings over three seeds and median latency over 36 warm BF16 replays, one per month and seed. As a baseline without weather uncertainty, we also use $W=16$ with the mean temperature path alone. For historical context, two of 21 teams exceeded 0.4925 on the provisional leaderboard (best 0.5077, \citealp[sheet L-score-2]{hong2016ProbabilisticEnergyForecasting}). We treat this ranking only as retrospective because the competition data may overlap with the data used for Timestral's post-training~\cite{petralia2026Timestral}.

The mixture rating can conceal differences in how forecasts respond to individual weather paths. We therefore measure $D$ against the original model, summing its numerator and denominator over months and seeds before division. On 100 paths in FP32, changing only the normalization to use history statistics gives $D=0.76\%$. We also vary the size and position of the window, comparing the last 16 patches with the last eight and with 16 evenly spaced patches. The last 16 give the lowest error in all 36 comparisons (pooled $D$ of 1.8\%, 17.7\% and 79.9\%, respectively).

At the scale of Table~\ref{tab:gefcom} (1000 paths, BF16), omitting $R$ from the shared pass raises the rating to 0.4965 at 258~ms but increases $D$ from 3.47\% to 6.02\%. Keeping $R$ at $W=16$ preserves the response more closely and changes monthly pinball loss from Full by 0.37\% in mean absolute terms (0.63\% at the 0.99 quantile).

\paragraph{Window selection.} To choose a window before observing demand, we forecast with Full in January and time Full, 512-hour truncation and $W=16,64$ from GPU inputs to quantiles, excluding simulation, selection and scoring. All seeds choose $W=16$, the fastest with $D\le10\%$. The net annual speedup is $2.62\times$ (geometric mean). Over the next 11 months $D$ peaks at 5.34\%. For capacity planning, we rank paths by peak hourly median load and ask how much peak demand we would miss by selecting a different path from Full. The largest shortfalls are 0.98\% (window) and 9.95\% (truncation).

To test whether a single choice in January transfers equally well across architectures, we repeat the comparison with Chronos-2 on the same paths. January's choice ($W=64$) exceeds the 10\% cap on $D$ in 27 of 33 ensembles. Widening the window to 256 tokens reduces this count to six. Screening $W=256$ using all 21 quantiles on eight paths from each current ensemble reduces it to two (maximum $D=10.48\%$) and matches Full's top path in 31 of 33 ensembles. The net annual speedup is $1.49\times$ and the rating is 0.3566 (Full, 0.3623).

\begin{figure}[!htb]
\centering
\includegraphics[width=.83\linewidth]{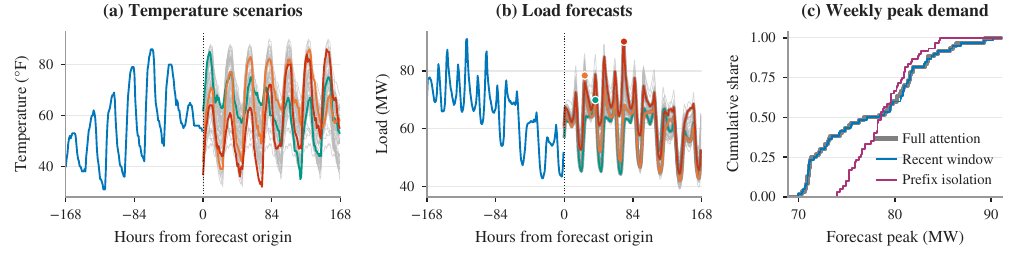}
\caption{GFC12 zone 10, week of April 21, 2008. (a) Paths with the lowest, middle and highest weekly peaks under full attention. (b) Hourly medians for $W=16$ and full attention (gray). Dots mark peaks. (c) Peaks across all 60 paths.}
\label{fig:case}
\end{figure}

\paragraph{Weekly peak demand.} To test peak selection over a shorter horizon, we construct 60 weekly temperature paths for GFC12 by shifting the same week in each of four prior years by $-7$ to $+7$ days~\citep[Eq.~3]{xie2018TemperatureScenarioGeneration}. With $W=16$, Timestral selects a path with the highest peak under Full in 101 of 110 cases (ten origins, 11 zones, ties included). The maximum shortfall is 0.45\%. Because zone 07 duplicates zone 03's history, we check that the match rate is similar when we count that history only once (92 of 100 cases). Figure~\ref{fig:case} shows the median case by peak range relative to median peak.

\FloatBarrier

\end{document}

%% file: figures/tables/window.tex
\multicolumn{6}{@{}l}{\emph{Six stress tests}} \\
Chronos-2 & \windowcell{1.337} & \windowcell{1.297} & \windowcell{1.179} & \windowcell{0.999} & \windowcell{1.000} \\
Chronos-2 (public data) & \windowcell{1.206} & \windowcell{1.187} & \windowcell{1.131} & \windowcell{1.026} & \windowcell{1.028} \\
Chronos-3 & \windowcell{1.332} & \windowcell{1.286} & \windowcell{1.233} & \windowcell{1.149} & \windowcell{1.097} \\
Timestral & \windowcell{1.692} & \windowcell{1.712} & \windowcell{1.001} & \windowcell{1.001} & \windowcell{1.001} \\
\addlinespace
\multicolumn{6}{@{}l}{\emph{All 30 tasks}} \\
Chronos-2 & \windowcell{1.120} & \windowcell{1.095} & \windowcell{1.062} & \windowcell{1.007} & \windowcell{0.999} \\
Chronos-2 (public data) & \windowcell{1.050} & \windowcell{1.045} & \windowcell{1.032} & \windowcell{1.001} & \windowcell{0.998} \\
Chronos-3 & \windowcell{1.118} & \windowcell{1.099} & \windowcell{1.077} & \windowcell{1.054} & \windowcell{1.038} \\
Timestral & \windowcell{1.333} & \windowcell{1.151} & \windowcell{0.997} & \windowcell{0.997} & \windowcell{0.997} \\

%% file: figures/tables/reuse.tex
\multicolumn{12}{@{}l}{\emph{Chronos-T5, 512-step context}} \\
8 $\times$ 256 & 1600\sd[000]{91} & 1293\sd[0.0$^{\ast}$]{0.3} & --\nosd[0.0] & \textbf{444}\sd[0.0]{0.3} & 2.91$\times$ & 3.60$\times$ & 1118\sd[0.0]{0.8} & --\nosd[0.0] & \textbf{306}\sd[0.0]{1.7} & 41.1 & \textbf{5.2} \\
8 $\times$ 1024 & OOM\nosd[000] & OOM\nosd[0.0$^{\ast}$] & --\nosd[0.0] & 1529\sd[0.0]{1.1} & -- & -- & OOM\nosd[0.0] & --\nosd[0.0] & 1099\sd[0.0]{0.8} & OOM & 19.1 \\
32 $\times$ 256 & OOM\nosd[000] & OOM\nosd[0.0$^{\ast}$] & --\nosd[0.0] & 1552\sd[0.0]{0.9} & -- & -- & OOM\nosd[0.0] & --\nosd[0.0] & 1107\sd[0.0]{0.5} & OOM & 19.5 \\
\midrule
\multicolumn{12}{@{}l}{\emph{Toto 1.0, 2048-step context}} \\
8 $\times$ 256 & 3164\sd[000]{68} & 45.7\sd[0.0$^{\ast}$]{0.0} & 69.0\sd[0.0]{0.1} & \textbf{30.7}\sd[0.0]{0.2} & 1.49$\times$ & 103$\times$ & 12.8\sd[0.0]{0.1} & 42.0\sd[0.0]{0.2} & \textbf{3.4}\sd[0.0]{0.0} & 3.7 & \textbf{1.7} \\
8 $\times$ 1024 & 15994\sd[000]{103} & 150\sd[0.0$^{\ast}$]{0.1} & 244\sd[0.0]{0.0} & \textbf{93.7}\sd[0.0]{0.0} & 1.61$\times$ & 171$\times$ & 48.7\sd[0.0]{0.1} & 167\sd[0.0]{0.7} & \textbf{12.1}\sd[0.0]{0.0} & 12.2 & \textbf{4.0} \\
32 $\times$ 1024 & 16897\sd[000]{242} & 582\sd[0.0$^{\ast}$]{0.1} & 955\sd[0.0]{0.6} & \textbf{352}\sd[0.0]{0.1} & 1.66$\times$ & 48.1$\times$ & 194\sd[0.0]{0.1} & 669\sd[0.0]{2.3} & \textbf{46.2}\sd[0.0]{0.1} & 46.4 & \textbf{13.4} \\
\addlinespace
\multicolumn{12}{@{}l}{\emph{Toto 1.0, 8192-step context}} \\
8 $\times$ 1024 & 16926\sd[000]{359} & 229\sd[0.0$^{\ast}$]{0.3} & 248\sd[0.0]{0.0} & \textbf{96.3}\sd[0.0]{0.0} & 2.38$\times$ & 176$\times$ & 69.8\sd[0.0]{1.5} & 168\sd[0.0]{0.3} & \textbf{12.3}\sd[0.0]{0.0} & 38.0 & \textbf{4.5} \\
32 $\times$ 1024 & 23175\sd[000]{112} & OOM\nosd[0.0$^{\ast}$] & 971\sd[0.0]{0.7} & \textbf{363}\sd[0.0]{0.0} & -- & 63.8$\times$ & OOM\nosd[0.0] & 673\sd[0.0]{0.5} & \textbf{46.9}\sd[0.0]{0.1} & OOM & 15.4 \\
\midrule
\multicolumn{12}{@{}l}{\emph{Moirai-MoE, 4096-step context}} \\
8 $\times$ 256 & 35048\sd[000]{61} & 376\sd[0.0$^{\ast}$]{0.2} & 340\sd[0.0]{0.8} & \textbf{222}\sd[0.0]{0.6} & 1.69$\times$ & 158$\times$ & 167\sd[0.0]{0.5} & 136\sd[0.0]{0.2} & \textbf{11.2}\sd[0.0]{0.0} & 25.2 & \textbf{6.9} \\
32 $\times$ 256 & OOM\nosd[000] & OOM\nosd[0.0$^{\ast}$] & 1241\sd[0.0]{1.1} & \textbf{754}\sd[0.0]{0.9} & -- & -- & OOM\nosd[0.0] & 538\sd[0.0]{1.9} & \textbf{38.7}\sd[0.0]{0.1} & OOM & 11.6 \\
\addlinespace
\multicolumn{12}{@{}l}{\emph{Moirai-MoE, 1680-step context (fev-bench)}} \\
64 $\times$ 100 & 6603\sd[000]{18} & 235\sd[0.0$^{\ast}$]{0.7$^{\ast}$} & 212\sd[0.0]{0.3} & \textbf{134}\sd[0.0]{0.1} & 1.75$\times$ & 49.2$\times$ & 111\sd[0.0]{0.4} & 84.7\sd[0.0]{0.3} & \textbf{5.2}\sd[0.0]{0.0} & 30.6 & \textbf{7.5} \\
64 $\times$ 1000 & OOM\nosd[000] & OOM\nosd[0.0$^{\ast}$] & 1876\sd[0.0]{7.1} & \textbf{1122}\sd[0.0]{0.2} & -- & -- & OOM\nosd[0.0] & 821\sd[0.0]{0.3} & \textbf{36.4}\sd[0.0]{0.0} & OOM & 25.6 \\
\midrule
\multicolumn{12}{@{}l}{\emph{Moirai 2.0, 4096-step context}} \\
8 $\times$ 9 & 163\sd[000]{0.6} & 11.6\sd[0.0$^{\ast}$]{0.0$^{\ast}$} & 11.6\sd[0.0]{0.0} & \textbf{11.1}\sd[0.0]{0.0} & 1.05$\times$ & 14.7$\times$ & 1.6\sd[0.0]{0.0} & 1.7\sd[0.0]{0.0} & \textbf{1.2}\sd[0.0]{0.0} & 0.3 & \textbf{0.1} \\
64 $\times$ 9 & 1086\sd[000]{1.1} & 27.9\sd[0.0$^{\ast}$]{0.0$^{\ast}$} & 25.5\sd[0.0]{0.1} & \textbf{21.9}\sd[0.0]{0.0} & 1.27$\times$ & 49.5$\times$ & 9.4\sd[0.0]{0.0} & 6.9\sd[0.0]{0.0} & \textbf{3.1}\sd[0.0]{0.0} & 1.8 & \textbf{0.5} \\
256 $\times$ 9 & 4253\sd[000]{1.2} & 90.5\sd[0.0$^{\ast}$]{0.0$^{\ast}$} & 80.9\sd[0.0]{0.1} & \textbf{67.6}\sd[0.0]{0.1} & 1.34$\times$ & 62.9$\times$ & 34.8\sd[0.0]{0.1} & 25.3\sd[0.0]{0.0} & \textbf{11.2}\sd[0.0]{0.0} & 7.0 & \textbf{1.7} \\

%% file: figures/tables/kernels.tex
FlashBranch & \textbf{89} & \textbf{1051} & \textbf{72} & \textbf{302} & \textbf{3611} \\
\midrule
Dense mask & 1125 & 7908 & 137 & 2892 & 28912 \\
FlashMask-4 & 109 & 1217 & 85 & 392 & 3942 \\
Block-sparse FA-4 & 208 & 2302 & 170 & 864 & 6623 \\
FlexAttention, Triton & 187 & 1436 & 107 & 824 & 6464 \\
FlexAttention, FA-4 & 130 & 1526 & 99 & 518 & 4596 \\
FlashInfer Cascade & 601 & 2281 & 744 & -- & -- \\
FastTree & -- & -- & 443 & -- & -- \\
Independent & 1712 & 3944 & 3861 & -- & -- \\
Two-pass & 802 & 3058 & 2753 & 2812 & 10153 \\
\midrule
\multicolumn{6}{@{}l}{\emph{FlashBranch speedup over FlashMask-4 by branch count (PathFM in parentheses)}} \\
64 (32) & 1.34$\times$ & 1.18$\times$ & 1.45$\times$ & 1.19$\times$ & 1.10$\times$ \\
256 (128) & 1.20$\times$ & 1.16$\times$ & 1.18$\times$ & 1.21$\times$ & 1.09$\times$ \\
1024 (512) & 1.22$\times$ & 1.19$\times$ & 1.10$\times$ & 1.30$\times$ & 1.07$\times$ \\

%% file: figures/tables/longtask.tex
Chronos-2 & GFC12 & 0.740 & \textbf{0.718} & 0.728 & 0.722 & 36.6 & 6.0 & 7.2 & 7.5 & 6.71 & 81.8 & 70.8 & 84.3 \\
 & GFC14 & 0.430 & \textbf{0.429} & 0.430 & 0.441 & 36.3 & 6.0 & 7.2 & 7.4 & 3.95 & 217.8 & 186.8 & 68.1 \\
 & GFC17 & \textbf{0.502} & 0.508 & \underline{0.504} & 0.511 & 36.7 & 6.0 & 7.2 & 7.5 & 6.62 & 121.0 & 114.9 & 101.2 \\
 & EPF BE & \textbf{0.503} & 0.553 & 0.531 & \underline{0.509} & 52.6 & 7.8 & 9.6 & 9.1 & 13.26 & 72.4 & 60.8 & 56.8 \\
 & EPF DE & \textbf{0.492} & 0.532 & \underline{0.523} & 0.555 & 52.7 & 7.8 & 9.6 & 9.0 & 32.57 & 30.0 & 21.4 & 46.8 \\
 & EPF FR & \textbf{0.361} & \textbf{0.361} & 0.364 & 0.378 & 52.6 & 7.8 & 9.6 & 9.1 & 15.36 & 64.4 & 54.3 & 64.9 \\
 & EPF NP & 0.659 & \textbf{0.611} & 0.626 & 0.671 & 52.6 & 7.8 & 9.6 & 9.1 & 5.05 & 46.9 & 48.0 & 26.5 \\
 & EPF PJM & 0.381 & \textbf{0.365} & 0.367 & 0.392 & 52.7 & 7.8 & 9.6 & 9.1 & 10.20 & 75.5 & 60.1 & 41.5 \\
\midrule
Chronos-3 & GFC12 & \textbf{0.523} & 0.609 & 0.606 & \underline{0.570} & 44.8 & 7.9 & 10.0 & 10.1 & 9.42 & 74.1 & 68.5 & 70.1 \\
 & GFC14 & \textbf{0.296} & 0.331 & 0.328 & \underline{0.318} & 44.3 & 7.9 & 10.0 & 10.0 & 5.33 & 182.4 & 176.5 & 129.4 \\
 & GFC17 & \textbf{0.347} & 0.422 & 0.410 & \underline{0.394} & 44.9 & 7.9 & 10.0 & 10.1 & 7.70 & 105.6 & 109.7 & 97.5 \\
 & EPF BE & \textbf{0.480} & 0.490 & 0.486 & \underline{0.483} & 65.5 & 11.0 & 11.8 & 13.1 & 16.26 & 35.6 & 29.9 & 35.3 \\
 & EPF DE & 0.474 & 0.510 & 0.505 & \textbf{0.471} & 65.6 & 11.0 & 11.8 & 13.1 & 37.31 & 39.3 & 36.8 & 41.0 \\
 & EPF FR & \textbf{0.330} & 0.350 & 0.362 & \underline{0.345} & 65.6 & 11.0 & 11.8 & 13.1 & 15.40 & 36.5 & 33.1 & 33.6 \\
 & EPF NP & \textbf{0.542} & \underline{0.605} & 0.616 & 0.612 & 65.4 & 11.0 & 11.8 & 13.1 & 5.23 & 45.7 & 39.2 & 48.9 \\
 & EPF PJM & 0.401 & 0.387 & 0.384 & \textbf{0.381} & 65.4 & 11.0 & 11.8 & 13.1 & 12.09 & 34.8 & 34.3 & 36.6 \\
\midrule
Timestral & GFC12 & \textbf{0.548} & 0.676 & 0.666 & \underline{0.549} & 72.3 & 9.1 & 11.0 & 11.2 & 9.80 & 100.9 & 105.7 & 3.7 \\
 & GFC14 & \textbf{0.284} & 0.492 & 0.439 & \underline{0.285} & 72.3 & 9.1 & 11.0 & 11.0 & 5.00 & 100.0 & 110.0 & 4.1 \\
 & GFC17 & \textbf{0.367} & 0.587 & 0.531 & \underline{0.368} & 72.3 & 9.1 & 11.0 & 11.2 & 7.09 & 99.3 & 99.2 & 3.5 \\
 & EPF BE & \textbf{0.475} & 0.513 & 0.525 & \textbf{0.475} & 121.3 & 10.6 & 14.5 & 13.7 & 16.91 & 78.2 & 74.3 & 1.7 \\
 & EPF DE & 0.505 & 0.534 & 0.521 & \textbf{0.503} & 121.3 & 10.6 & 14.5 & 13.7 & 31.70 & 35.4 & 34.5 & 1.3 \\
 & EPF FR & \textbf{0.317} & 0.354 & 0.339 & \underline{0.319} & 121.3 & 10.6 & 14.5 & 13.7 & 15.29 & 62.9 & 98.1 & 1.7 \\
 & EPF NP & 0.549 & \textbf{0.538} & 0.551 & 0.552 & 121.3 & 10.6 & 14.4 & 13.7 & 6.72 & 47.2 & 38.4 & 2.0 \\
 & EPF PJM & 0.379 & 0.426 & 0.394 & \textbf{0.377} & 121.3 & 10.6 & 14.5 & 13.7 & 13.95 & 34.1 & 32.8 & 5.8 \\

%% file: figures/tables/window-pairs.tex
GFC12 & 110 & 1.000 & 1.005 & 3.7 & 7.6 & 72.3 & 11.2 & 6.45$\times$ & 11.2 & 11.1 & $W=16$ & 3.17$\times$ \\
GFC14 & 20 & 1.006 & 0.995 & 4.1 & 6.7 & 72.3 & 11.1 & 6.53$\times$ & 11.1 & 10.9 & $W=16$ & 4.27$\times$ \\
GFC17 & 160 & 1.002 & 1.007 & 3.5 & 5.7 & 72.3 & 11.2 & 6.45$\times$ & 11.2 & 11.1 & $W=16$ & 4.24$\times$ \\
\addlinespace[2pt]
EPF BE & 20 & 1.000 & 1.003 & 1.7 & 4.2 & 121.2 & 13.7 & 8.87$\times$ & 13.7 & 13.4 & $W=16$ & 5.32$\times$ \\
EPF DE & 20 & 0.997 & 0.990 & 1.3 & 3.3 & 121.2 & 13.7 & 8.87$\times$ & 13.7 & 13.4 & $W=16$ & 5.32$\times$ \\
EPF FR & 20 & 1.006 & 1.010 & 1.7 & 5.5 & 121.3 & 13.7 & 8.88$\times$ & 13.6 & 13.4 & $W=16$ & 5.34$\times$ \\
EPF NP & 20 & 1.004 & 1.010 & 2.0 & 5.4 & 121.3 & 13.7 & 8.88$\times$ & 13.7 & 13.4 & $W=16$ & 5.33$\times$ \\
EPF PJM & 20 & 0.997 & 1.003 & 5.8 & 10.0 & 121.3 & 13.7 & 8.88$\times$ & 13.6 & 13.4 & $W=16$ & 5.32$\times$ \\
\addlinespace[2pt]
Air Quality & 80 & 1.002 & 1.009 & 9.8 & 21.5 & 72.4 & 16.2 & 4.46$\times$ & 16.3 & 16.1 & $W=16$ & 3.12$\times$ \\
ENTSO-E 15m & 120 & 1.000 & 0.997 & 11.1 & 20.3 & 112.1 & 13.9 & 8.04$\times$ & 14.0 & 13.7 & Full & 0.93$\times$ \\
ENTSO-E 1h & 120 & 1.000 & 0.996 & 7.2 & 11.1 & 114.2 & 16.8 & 6.81$\times$ & 16.8 & 16.6 & $W=16$ & 4.42$\times$ \\
ENTSO-E 30m & 120 & 1.004 & 0.990 & 10.9 & 15.2 & 112.1 & 14.0 & 8.00$\times$ & 13.9 & 13.8 & Full & 0.93$\times$ \\
\addlinespace[2pt]
Solar 15m & 20 & 0.998 & 1.002 & 5.9 & 7.3 & 206.9 & 22.5 & 9.20$\times$ & 22.5 & 22.1 & $W=16$ & 5.48$\times$ \\
Solar 1h & 20 & 1.000 & 0.996 & 3.1 & 6.8 & 204.3 & 20.0 & 10.22$\times$ & 20.0 & 19.6 & $W=16$ & 5.86$\times$ \\

%% file: figures/tables/public.tex
Full attention & 36.6 & 0.761 & 0.444 & 0.516 & 97.2 & 48.2 & 47.1 & -- & -- & -- \\
$W=64$ & 7.5 & \textbf{0.707} & \textbf{0.427} & 0.511 & 95.5 & 117.8 & 110.8 & 112.2 & 105.8 & 114.3 \\
$W=256$ & 21.7 & 0.758 & 0.433 & \textbf{0.507} & 93.3 & 51.9 & 48.5 & 24.4 & 25.2 & 21.9 \\

%% file: figures/tables/selection.tex
None & 3 & 10 & 10 & 1 & 1.016 & 217.8\% & 5 & 5.03$\times$ & 1.60$\times$ \\
50\% & 4 & 4 & 12 & 4 & 1.008 & 81.8\% & 4 & 3.92$\times$ & 1.44$\times$ \\
25\% & 7 & 0 & 10 & 7 & 1.001 & 35.3\% & 2 & 2.69$\times$ & 1.21$\times$ \\
10\% & 8 & 0 & 8 & 8 & 1.000 & 16.5\% & 2 & 2.39$\times$ & 1.14$\times$ \\

%% file: figures/tables/screening.tex
Timestral & 16 & 0 & 7 & 2 & 1.000 & 1.0062 & 13.63\% & 1.28\% & $7.76\times$ \\
 & 64 & 0 & 3 & 1 & 0.999 & 1.0056 & 11.60\% & 0.79\% & $3.14\times$ \\
 & Screen & 2 & 6 & 2 & 1.000 & 1.0062 & 10.28\% & 1.28\% & $2.29\times$ \\
\addlinespace[2pt]
Chronos-2 & 64 & 0 & 54 & 14 & 1.020 & 1.1295 & 123.58\% & 24.91\% & $5.41\times$ \\
 & 256 & 0 & 12 & 4 & 0.999 & 1.0078 & 20.02\% & 1.25\% & $1.71\times$ \\
 & Screen & 5 & 9 & 3 & 0.999 & 1.0054 & 16.67\% & 1.25\% & $1.13\times$ \\
\addlinespace[2pt]
Chronos-3 & 64 & 0 & 54 & 14 & 1.046 & 1.1794 & 151.19\% & 21.48\% & $4.85\times$ \\
 & 256 & 0 & 51 & 14 & 1.014 & 1.1402 & 95.37\% & 11.05\% & $1.63\times$ \\
 & Screen & 50 & 1 & 1 & 1.000 & 1.0037 & 13.48\% & 1.85\% & $0.84\times$ \\

%% file: figures/tables/target.tex
Chronos-2 & Pretrained & Full attention & 0.649\nosd & \textbf{0.430}\nosd & \textbf{0.485}\nosd & \textbf{0.881}\nosd & \textbf{0.283}\nosd & \textbf{0.685}\nosd & 0.534\nosd \\
 &  & Prefix isolation & 0.812\nosd & 0.607\nosd & 0.791\nosd & 1.079\nosd & 0.403\nosd & 0.779\nosd & 0.714\nosd \\
 &  & Recent window & \textbf{0.609}\nosd & \underline{0.441}\nosd & \underline{0.491}\nosd & \underline{0.883}\nosd & \textbf{0.283}\nosd & \underline{0.697}\nosd & \textbf{0.533}\nosd \\
\addlinespace
 & Fine-tuned & Full attention & \textbf{0.460}\sd{0.003} & \textbf{0.349}\sd{0.002} & \textbf{0.373}\sd{0.001} & \textbf{0.824}\sd{0.002} & 0.274\sd{0.001} & \textbf{0.642}\sd{0.004} & \textbf{0.453}\sd{0.000} \\
 &  & Prefix isolation & 0.537\sd{0.008} & 0.385\sd{0.004} & \underline{0.392}\sd{0.007} & 0.849\sd{0.006} & 0.285\sd{0.008} & 0.682\sd{0.020} & 0.487\sd{0.003} \\
 &  & Recent window & \underline{0.502}\sd{0.001} & \underline{0.365}\sd{0.000} & 0.414\sd{0.001} & \underline{0.847}\sd{0.001} & \textbf{0.269}\sd{0.000} & \underline{0.661}\sd{0.001} & \underline{0.475}\sd{0.000} \\
\midrule
Chronos-3 & Pretrained & Full attention & \textbf{0.335}\nosd & \textbf{0.250}\nosd & \textbf{0.277}\nosd & \textbf{0.816}\nosd & \textbf{0.217}\nosd & \textbf{0.645}\nosd & \textbf{0.372}\nosd \\
 &  & Prefix isolation & 0.499\nosd & 0.329\nosd & 0.446\nosd & 0.954\nosd & 0.271\nosd & 0.779\nosd & 0.495\nosd \\
 &  & Recent window & \underline{0.431}\nosd & \underline{0.279}\nosd & \underline{0.375}\nosd & \underline{0.823}\nosd & \underline{0.247}\nosd & \underline{0.662}\nosd & \underline{0.427}\nosd \\
\addlinespace
 & Fine-tuned & Full attention & \textbf{0.330}\sd{0.001} & \textbf{0.245}\sd{0.000} & \textbf{0.271}\sd{0.000} & \textbf{0.810}\sd{0.001} & \textbf{0.210}\sd{0.000} & \textbf{0.637}\sd{0.001} & \textbf{0.365}\sd{0.000} \\
 &  & Prefix isolation & 0.364\sd{0.001} & 0.252\sd{0.001} & \underline{0.300}\sd{0.001} & 0.821\sd{0.004} & 0.236\sd{0.001} & 0.659\sd{0.006} & 0.390\sd{0.001} \\
 &  & Recent window & \underline{0.358}\sd{0.001} & \underline{0.250}\sd{0.001} & 0.302\sd{0.000} & \underline{0.818}\sd{0.002} & \underline{0.234}\sd{0.001} & \underline{0.650}\sd{0.002} & \underline{0.387}\sd{0.000} \\
\midrule
Timestral & Pretrained & Full attention & \textbf{0.496}\nosd & \textbf{0.271}\nosd & \textbf{0.330}\nosd & \textbf{0.855}\nosd & \textbf{0.249}\nosd & \textbf{0.723}\nosd & \textbf{0.436}\nosd \\
 &  & Prefix isolation & 0.851\nosd & 0.436\nosd & 0.611\nosd & 1.218\nosd & 0.640\nosd & 0.908\nosd & 0.737\nosd \\
 &  & Recent window & \underline{0.497}\nosd & \textbf{0.271}\nosd & \textbf{0.330}\nosd & \underline{0.859}\nosd & \textbf{0.249}\nosd & \textbf{0.723}\nosd & \textbf{0.436}\nosd \\
\addlinespace
 & Fine-tuned & Full attention & \textbf{0.506}\sd{0.004} & \textbf{0.287}\sd{0.001} & \textbf{0.320}\sd{0.000} & \textbf{0.806}\sd{0.003} & \textbf{0.234}\sd{0.001} & \textbf{0.652}\sd{0.002} & \textbf{0.423}\sd{0.001} \\
 &  & Prefix isolation & 0.528\sd{0.005} & 0.324\sd{0.002} & 0.345\sd{0.001} & 0.838\sd{0.006} & 0.254\sd{0.002} & 0.715\sd{0.004} & 0.456\sd{0.001} \\
 &  & Recent window & \textbf{0.506}\sd{0.004} & \textbf{0.287}\sd{0.001} & \textbf{0.320}\sd{0.000} & \underline{0.808}\sd{0.004} & \textbf{0.234}\sd{0.001} & \textbf{0.652}\sd{0.002} & \textbf{0.423}\sd{0.001} \\